\documentclass[letterpaper]{article}
\usepackage{aaai2027}
\usepackage[hyphens]{url}
\usepackage{graphicx}
\usepackage{natbib}
\usepackage{caption}
\usepackage{algorithm}
\usepackage{algorithmic}
\usepackage{booktabs}
\usepackage{amsmath,amssymb,amsthm}
\newtheorem{proposition}{Proposition}
\newtheorem{lemma}{Lemma}
\newtheorem{assumption}{Assumption}
\newtheorem{remark}{Remark}

\title{When Does Model Space Strip Nuisance Information?\\
A Feasibility Theory and Closed-Form Mechanisms for Fault Diagnosis}
\author{
    Ao Chen\textsuperscript{\rm 1,\rm 2,\rm 3},
    Zi Zhang\textsuperscript{\rm 1,\rm 2,\rm 3},
    Pengpeng Chen\textsuperscript{\rm 1,\rm 2,\rm 3}\corresponding
}
\affiliations{
    \textsuperscript{\rm 1}School of Computer Science and Technology / School of Artificial Intelligence,\\
    China University of Mining and Technology\\
    \textsuperscript{\rm 2}Mine Digitization Engineering Research Center of the Ministry of Education\\
    \textsuperscript{\rm 3}Jiangsu Provincial Industrial Technology Engineering Center for Intelligent Sensing\\
    and Emergency IoT in Underground Space\\
    Xuzhou 221116, China\\
    \{chenao57, zizhang, chenp\}@cumt.edu.cn
}

\nocopyright
\begin{document}

\maketitle

\begin{abstract}
The parameters of a dynamical model fitted to each segment of a
machine's vibration signal form a representation of that segment, but
one that encodes the operating condition and the individual unit far
more than an incipient fault. When can this model space strip the
nuisance without task labels? We
answer with a feasibility theory whose two quantities need only healthy data
and candidate fault displacements: the component \emph{transverse} to the
orbit that healthy data traces across operating conditions, setting the
detection law, and the angular separation
between fault classes, diagnosing directional typing. A fault landing
on the orbit, the
theory shows, is indistinguishable from an unseen operating condition unless
that condition is measured. It also proves a floor: no procedure calibrates
a new unit's expected false-alarm rate more tightly than the units seen
allow, no matter the window count. Each feasible regime gets a closed-form
mechanism, no fault labels required. Across four bearing and motor
benchmarks under leakage-free protocols, the model-space representation
improves on the same geometry applied to signal features, ties the
strongest classical and learned
baselines in our comparison at a fraction of the learned methods' cost, and warns
early where naive thresholds break down. Where the theory marks a regime
infeasible, the method fails as predicted.
\end{abstract}

\begin{links}
    \link{Code}{https://github.com/Alexs57/ModelSpace-Nuisance}
\end{links}

\section{Introduction}

Consider the standard recipe of model-space learning: slice a vibration
signal into segments, fit a small dynamical model to each, and treat
the fitted parameters as the representation of the segment
\citep{chen2014learning,rodan2011minimum}. The recipe
is attractive because it is closed-form and label-free, and it fails
in a characteristic way: the parameters encode the dynamics
faithfully, but the dynamics are dominated by the operating condition
(speed, load) and by unit-to-unit differences rather than by the
incipient fault of interest. A generative fit spends its capacity on
the largest sources of variance, and the fault is rarely among
them.

The standard response abandons the unsupervised setting: given fault
labels, invariant features can be learned discriminatively, and a large
literature does so with adversarial and disentangling objectives
\citep{ganin2016domain,guo2025deep,hua2025domain}. We pursue
the question that label supervision sidesteps. Can the \emph{structure} of
a model class separate task-relevant from nuisance information on its own,
and when is that even possible? The literature offers no sharp answer:
feature disentanglement assumes the labels away, Koopman models study single
systems, leaving unit and condition variation out of scope
\citep{takeishi2017learning,lee2024datadriven}, and identifiability
theory \citep{khemakhem2020variational,vonkugelgen2021self} recovers latent
coordinates rather than deciding label-free feasibility.

Our claim is that feasibility is charted by two geometric diagnostics, both
readable from healthy data and a candidate fault displacement. Healthy
segments recorded across operating conditions trace an orbit in model space,
and healthy data alone fixes that structure: the orbit, the nuisance metric,
and the population null law, though never a new unit's realized offset (Prop.~A.7). A fault's whitened displacement
\emph{transverse} to the orbit measures the signal that survives
condition-blind deployment:
Prop.~\ref{prop:detect} turns it into an AUROC law, and
Prop.~\ref{prop:death} shows that a displacement landing on the healthy
family is provably undetectable unless the condition is measured. The angular separation between
different classes' displacement directions diagnoses how much
direction-only class information survives; when those directions
collapse, a displacement
carries no class signal beyond severity-tracking magnitude, so ours
instead recovers typing from the measured speed through bearing
physics. These diagnostics, computed before any detector ran (from
displacements constructed in advance on synthetic systems, and as a
post-hoc audit of held-out damage on the benchmarks), matched which
sub-tasks succeeded and which did not.

\begin{figure*}[t]
\centering
\includegraphics[width=0.68\textwidth]{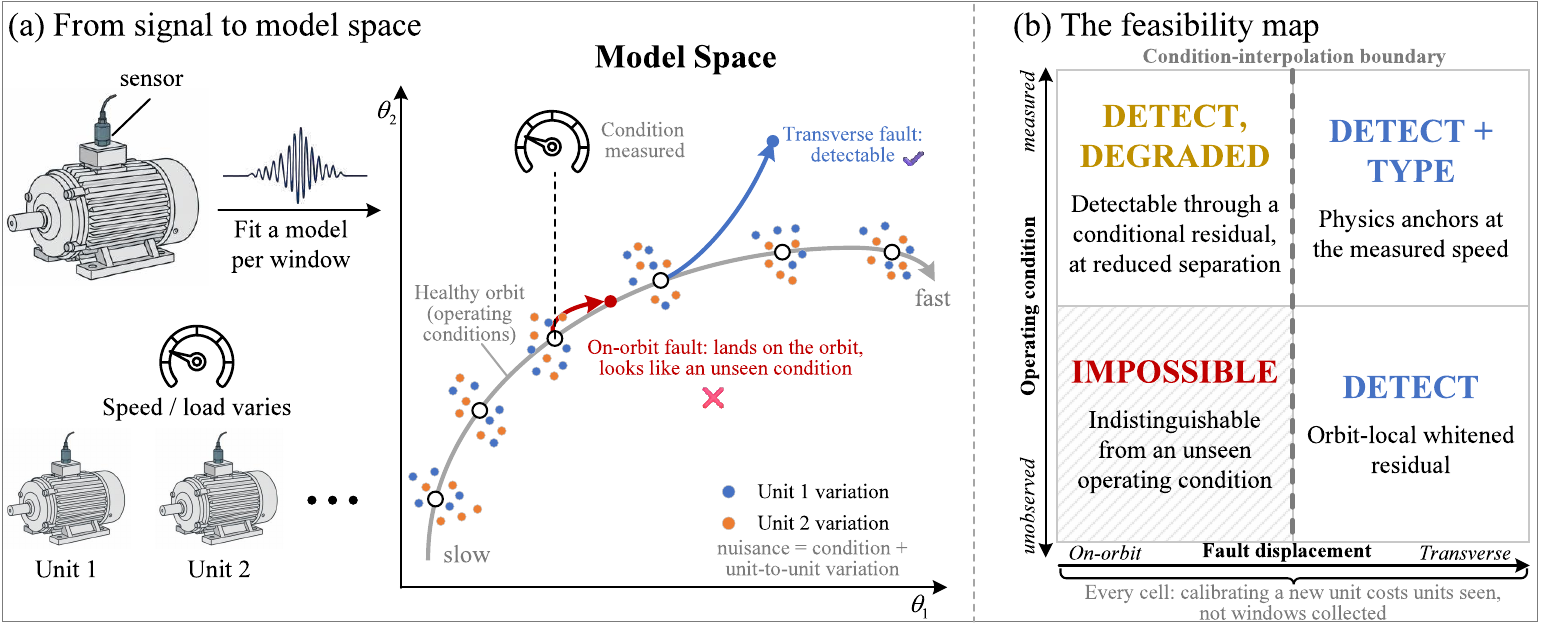}
\caption{(a) Each signal window becomes a point in model space. Healthy
operation traces an orbit as speed and load vary, and units scatter
around it (together, the nuisance). A displacement landing on the orbit
mimics an unseen condition; a transverse one leaves the orbit and is
detectable; a measured condition pins the reference. (b) The
feasibility map. All four cells share one detection target, power
averaged over a random new unit; the bracket marks calibration
of a new unit's expected false-alarm rate (Prop.~\ref{prop:units}). Synthetic R4 anchors the on-orbit column,
Paderborn the transverse column, the motor rig the
condition-interpolation boundary, and XJTU-SY the calibration bracket.}
\label{fig:phase}
\end{figure*}

This paper contributes:
\begin{itemize}
\item \textbf{A feasibility theory} that predicts which sub-tasks are
possible before any detector runs, from two quantities computed from
healthy data and a fault displacement (a candidate model before
deployment, or held-out damage as a post-hoc audit), with a provably
infeasible cell (Fig.~\ref{fig:phase}). Its detection law restates
classical results; its calibration result does not: a
minimax lower bound pricing a new unit's false-alarm calibration in
units seen, not windows collected, with a rate-matching upper bound.
\item \textbf{Two closed-form mechanisms} that need no fault labels, one per
feasible regime: orbit-local whitened residuals for detection, and
physics-anchored order-domain scoring against known anchors (using bearing
geometry and a measured speed) for selective typing
(Algs.~\ref{alg:detect}, \ref{alg:type}).
\item \textbf{Empirical validation} on four bearing and motor benchmarks
under leakage-free protocols, each pinning a map region,
with failures reported alongside confirmations.
\end{itemize}

\section{Related Work}

Representing each signal segment by a fitted model, and learning in the
resulting space of models, comes out of cognitive fault diagnosis
\citep{chen2014learning,rodan2011minimum}, with supervised metric
\citep{chen2015model}, continuous-time \citep{zhou2026adjoint}, and
anomaly-detection and fault-diagnosis
\citep{chen2025efficient,zhou2025fault} variants.
That work gives us the representation but is silent on which of its
coordinates carry the fault and which carry the operating condition, the
question we take up.

The dominant route to condition-invariant diagnosis learns invariant
features discriminatively, with causal, disentangled, or adversarial
objectives
\citep{guo2025deep,xie2025invariant,hua2025domain,wang2026integrating} and
prototype- or contrastive open-set training
\citep{peng2023openset,chen2026uncertainty,sun2025selfsupervised}. That line of work
needs fault labels or a fixed list of fault classes, and our diagnostics say
why this is not incidental: in every unsupervised representation we test, the
displacement directions of distinct fault classes are nearly collinear, so
the labels resolve what the geometry cannot. Two healthy-only lines are
closest. Invariant anomaly detection regularizes a detector toward
invariance across training environments using normal data only
\citep{carvalho2023invariant}, and data normalization in structural
health monitoring strips environmental and operational variation from
damage-sensitive features of a single monitored structure by subspace
projection or cointegration \citep{sohn2007effects,cross2011cointegration}.
Our orbit is built in closed form across the units and conditions
of a whole population, and we ask the prior question both lines take for
granted, of whether a label-free quotient, a statistic that cancels
condition and unit, exists at all
(Props.~\ref{prop:detect}, \ref{prop:death}, A.7).

The theory borrows its vocabulary from identifiability but inverts the aim.
iVAE \citep{khemakhem2020variational} and content--style theory
\citep{vonkugelgen2021self} recover latent coordinates under generative
assumptions; we ask only that a \emph{decision statistic} be invariant, not
that coordinates be recovered \citep{reizinger2025cross}, and the closed-form
statistic needs none of the permutation alignment that comparing retrained
networks demands \citep{ainsworth2023git}. The same closed-form stance
separates us from Koopman fault detection
\citep{takeishi2017learning,bakhtiaridoust2023datadriven,lee2024datadriven},
which models single systems and so does not meet the unit and condition
variation that makes the open-world problem hard. The physical anchors our
typing rests on (envelope analysis and bearing characteristic
frequencies) are themselves classical
\citep{randall2011rolling,antoni2006spectral}; what we add is the
paired-sideband robustness device and an account of when such anchoring is
necessary at all.

\section{The Feasibility Map}

A fixed closed-form map $\varphi$ takes a signal
segment $y_{1:L}$ to $\theta\in\mathbb{R}^d$; we call it a
\emph{chart} because it is a coordinate map into model space, fixed
once and never trained. The \emph{carrier} half solves ridge AR($p$),
\begin{equation*}
\hat a=\arg\min_a\sum\nolimits_t\big(y_t-\textstyle\sum_{k=1}^p a_k
y_{t-k}\big)^2+\lambda L\|a\|^2,
\end{equation*}
on the raw signal with $p{=}24$ and $\lambda>0$. The \emph{envelope} half applies the same
estimator ($p{=}16$) to the decimated Hilbert envelope of the excited
resonance band. The chart $\theta$ concatenates both coefficient vectors
with log-scale terms, giving $d=45$. Both fits are unique convex minimizers and involve no training,
initialization, or labels. The geometry does not depend on the
particular coordinates of $\varphi$, and the construction accepts any
chart: the experiments also run an augmented chart appending a competing
detector's quantile features.

These coordinates respond to three factors at once, which we model as
\begin{equation}
\theta \;=\; m(h,c,u) + \eta,
\label{eq:model}
\end{equation}
with health state $h\in\{0\}\cup F$ ($0$ healthy), operating condition
$c\in\mathcal{C}$, physical unit $u\in\mathcal{U}$, and estimation
noise $\eta$, $\mathrm{cov}(\eta)=\Sigma_n$. Healthy nuisance
decomposes as $m(0,c,u)=\mu_0+\delta_c+\delta_u$, where the unit offset
$\delta_u$ has covariance $\Sigma_U$; the \emph{condition centroids}
are $\mu_c=\mu_0+\delta_c$, and the span of their differences
(dimension at most $|\mathcal{C}|-1$) is the \emph{condition-orbit
span} $V$, with $r=\dim V$. A fault
displaces the chart by $d_f(c,u)=m(f,c,u)-m(0,c,u)$. We take the nuisance
$\delta_u+\eta$ to be Gaussian and a fault to be a deterministic mean
shift under that noise (formal assumptions in the appendix).

What is observed differs sharply across the
three factors. The condition $c$ is often cheaply measured (tachometer,
load cell). A \emph{new} unit, by contrast, arrives uncalibrated, with its
offset $\delta_u$ unobserved, and no fault labels are available.
``Label-free'' means exactly this: healthy training data carry condition
labels and unit identities, the detector reads neither the condition nor
the speed at test time, and a measured condition is used only for typing
(with bearing geometry) and for faults that mimic a condition change
(Prop.~\ref{prop:death}).

A label-free decision must therefore discount that unobserved variation by
geometry. Let $W=\hat\Sigma^{-1/2}$ be the \emph{invariance metric}, where $\hat\Sigma$ is the pooled
\emph{within-condition, across-unit} healthy covariance, so that
$\hat\Sigma\approx\Sigma_U+\Sigma_n$
(Remark~\ref{rem:whiten} explains why this scope is the right one). For
a displacement $d$, define the \emph{inside-fraction} and the
\emph{transverse noncentrality}
\begin{equation}
\rho(d)=\frac{\|P_{WV}\,Wd\|}{\|Wd\|},
\qquad
\lambda_\perp(d)=\|Wd\|^2\big(1-\rho(d)^2\big),
\label{eq:rho}
\end{equation}
where $P_{WV}$ projects onto the whitened orbit span. Here $\rho$ is
the fraction of a displacement lying inside the orbit span, and
$\lambda_\perp$ is its squared transverse component in noise units.
Transverse detection power will be a function of $\lambda_\perp$
(Prop.~\ref{prop:detect}); typing information, of the angles between
the $Wd_f$ of different fault classes. Evaluating either needs no
detector and no training labels, but it does need a displacement to
test: a candidate fault model before deployment, or damaged data for a
post-hoc audit. Healthy data alone identifies the orbit, the metric,
and the population null law, but not the coordinates of any particular
fault.

Transversality and observability organize this geometry into a map
(Fig.~\ref{fig:phase}) for one detection target: power averaged over a
randomly drawn new unit, with the level holding at every unobserved
condition whose centroid lies in the orbit's affine span. Transverse
noncentrality governs a detectability law (Prop.~\ref{prop:detect}); a
displacement landing on the healthy family is provably blind unless the
condition is measured (Prop.~\ref{prop:death}); and calibrating a new
unit is priced in units, not windows (Prop.~\ref{prop:units}). The map is
one characterization, though not in general an iff: $\lambda_\perp>0$
suffices for detection, and a fault law matching a healthy one makes it
impossible. For Gaussian mean shifts the two meet when such centroids
fill the orbit's affine span, the worst case the target guards against;
faults that also alter the noise law can fall between them. Each section
pairs a governing result (formal version and proof in the appendix) with
the mechanism it permits and its benchmarks.

\section{The Transverse Cell: Detection}

A fault is detectable when its whitened displacement points away from the
healthy orbit, and the AUROC is a closed-form function of how far.

\begin{proposition}[Transverse detectability; formal version
Prop.~A.2]\label{prop:detect}
For a purely transverse displacement ($P_{WV}Wd=0$), the
known-condition whitened residual norm-square is $\chi^2_d$ under
$H_0$ and noncentral $\chi^2_d(\lambda_\perp)$ under the fault. Hence
$\mathrm{AUROC}=h_d(\lambda_\perp)$ with $h_d$ strictly increasing and
$h_d(\lambda)\approx\Phi\big(\lambda/(2\sqrt{d+\lambda})\big)$; a
heterogeneous population averages $h_d$ over its $\lambda_\perp$'s.
\end{proposition}

This is the feasibility diagnostic in quantitative form. Synthetic
mechanisms succeed at $\sqrt{\lambda_\perp}\approx3.7$ noise units and
fail at $0.3$ (Table~\ref{tab:synth}), and the transverse
displacements of Paderborn real damage span $10$--$66$, which is why
detection is feasible there. A displacement need not be purely
transverse. Projecting out the orbit span gives
$q(\theta)=\|(I-P_{WV})W(\theta-\mu_c)\|^2$, identical for every
admissible $c$, which is $\chi^2_{d-r}$ under $H_0$ and noncentral
$\chi^2_{d-r}(\lambda_\perp)$ under any mean-shift fault, whatever $\rho$
(Cor.~A.1). The deployed score $s(\theta)=\min_c\|W(\theta-\mu_c)\|$
satisfies $s^2=q+\min_c\|P_{WV}W(\theta-\mu_c)\|^2$, so a longitudinal
component or a wrong nearest centroid can only raise it. These laws hold
for population geometry; the deployed threshold is calibrated empirically
(calibration section).

\begin{remark}[Whitening scope; formal version Prop.~A.1]\label{rem:whiten}
The invariance metric must whiten by every nuisance the decision should
ignore. Pooling the healthy covariance \emph{within conditions but across
units} estimates $\Sigma_{tot}=\Sigma_U+\Sigma_n$, the optimal scope under
a diffuse fault prior; pooling within (condition, unit) cells instead
treats the unit offset $\delta_u$ as signal. The ablation matches this
prediction: the wrong scope costs $0.969\to0.929$ (Table~\ref{tab:ablation}).
\end{remark}

\begin{remark}[Distance to orbit; formal version Prop.~A.3]\label{rem:dist}
The statistic $s$ is invariant to
which condition attains the minimum, so detection never needs the
condition correctly assigned, though \emph{reporting} it does
(Prop.~A.3).
\end{remark}

\begin{algorithm}[t]
\caption{Open-world detection (healthy data only)}
\label{alg:detect}
\begin{algorithmic}[1]
\REQUIRE healthy windows over conditions; new window $y^*$
\STATE fit the chart $\theta_i$ per window (closed-form ridge AR
$+$ envelope AR)
\STATE standardize on healthy data; estimate $\hat\Sigma$ as the pooled
\emph{within-condition, across-unit} Ledoit--Wolf covariance;
$W\leftarrow\hat\Sigma^{-1/2}$
\STATE compute condition centroids $\mu_c$ on the standardized data
\STATE score $s(y^*)\leftarrow\min_c\|W(\theta^*-\mu_c)\|$
\STATE threshold by nested leave-one-unit calibration (conservative;
see the audit)
\end{algorithmic}
\end{algorithm}

Algorithm~\ref{alg:detect} turns the residual statistic
into a procedure on healthy data alone. Whitening by $W$, pooled within
condition and across units, folds down both the unit offset $\delta_u$
and the estimation noise, the two sources the decision must ignore
(Remark~\ref{rem:whiten}); subtracting the nearest condition centroid
removes $\delta_c$, and the minimum over conditions makes the score the
distance to the orbit \emph{as a set}, so a window need not be assigned
its true condition (Remark~\ref{rem:dist}). The estimated quantities are
centroids, scales, and one covariance, with no iterative training and no
fault label. Under population geometry the minimum is stochastically
smaller than $\chi^2_d$, but the observed heavy tail lives between units
rather than within them, so the threshold is a unit-level cross-conformal quantile
(Alg.~\ref{alg:detect}'s nested calibration), holding out whole units.

\begin{remark}[Gauge invariance; formal version Prop.~A.6]\label{rem:gauge}
With the unshrunk empirical covariance, $s(\cdot)$ is pointwise invariant
under any invertible affine reparametrization applied to all windows, the
closed-form sense in which the representation is refit-stable; separately
trained networks need nontrivial permutation alignment before their
parameters can even be compared \citep{ainsworth2023git}. The deployed
Ledoit--Wolf estimate \citep{ledoit2004well} can change under a general
affine reparametrization, by an amount bounded in Prop.~A.6.
\end{remark}

Throughout, we fit the chart per window in closed form,
fit the geometry on healthy data only, and evaluate by leaving out whole
units or conditions, so that windows from a held-out unit never enter
training and our mechanisms see no fault labels. Baselines train on the
same healthy data, and condition labels are granted to per-condition
variants. Every quantitative prediction below was logged before its
run, and failures are reported alongside confirmations.\footnote{Predictions are recorded in the
experiment-script headers, and a ledger links each prediction to its
outcome, failures included; scripts, ledger, and code are released at
the code link. Apart from two experiments added during review, the
predictions and their recorded outcomes match the submitted code
supplement.}

\textbf{Synthetic.} Where ground truth is known, the diagnostic must
predict feasibility in advance. We drive a second-order resonator through four
regimes that control how fault and condition act on the dynamics. In
\textbf{R1} they touch disjoint parts: condition drives excitation color and
gain, while the fault drives damping. \textbf{R2} is bearing-like partial
entanglement, where speed scales both the resonance and an impact rate.
In \textbf{R3} the fault shifts the same frequency that speed scales,
within the condition spread. \textbf{R4} is a \emph{ghost-speed} fault
moving exactly along the healthy condition curve, the infeasible regime we
return to with Prop.~\ref{prop:death}. Table~\ref{tab:synth} compares
three estimators on the same chart: \emph{raw} (standardized
coefficients), the \emph{quotient} (whitened, orbit span projected out,
so it sees no condition at test time), and the \emph{conditional}
residual (whitened, centered on the measured condition's centroid).

\begin{table}[t]
\centering
\small
\begin{tabular}{@{}lcccc@{}}
\toprule
Regime & raw & quotient & conditional & $\rho$ \\
\midrule
R1 orthogonal & $0.006$ & $0.840$ & $0.945$ & $0.77$ \\
R2 bearing-like & $0.864$ & $0.910$ & $0.974$ & $0.84$ \\
R3 range-overlap & $0.547$ & $0.971$ & $1.000$ & $0.78$ \\
R4 on-orbit ghost & $0.024$ & $0.003$ & $\mathbf{0.838}$ & $\mathbf{0.99}$ \\
\bottomrule
\end{tabular}
\caption{Synthetic feasibility experiment (AR chart; fault-clustering NMI on
held-out windows; $\rho$ = worst-class inside-fraction). The quotient
restores clustering wherever displacement is transverse, and range
overlap alone does not prevent recovery (R3); the on-orbit
R4 defeats every condition-blind estimator, the diagnostic flags it in
advance ($\rho=0.99$), and measuring $c$ restores fault clustering
(Prop.~\ref{prop:death}).}
\label{tab:synth}
\end{table}

\textbf{Paderborn.} Paderborn \citep{lessmeier2016condition} pins the
transverse-and-detectable cell with real damage, real unit-to-unit
variability, and a genuine condition shift, while the condition is left
unobserved at test time. The benchmark has 32 bearings $\times$ 4
operating conditions (1500/900\,rpm, two torques, two radial forces)
$\times$ 20 records at 64\,kHz; we use the hard, real-damage subset: 6
healthy, 5 outer-race, and 6 inner-race units with accelerated-lifetime
damage. Windows are $0.256$\,s (untuned; $0.064$--$1.024$\,s gives
$0.941$--$0.975$, appendix, \emph{Window Length}), 80 per (unit, condition) cell. We fit the
geometry on healthy units only and evaluate leave-one-healthy-unit-out
(LOO; 6 rotations, $1{,}600$ training windows each).

Baselines train on the same healthy data, with condition labels
granted to per-condition variants. The strongest classical family in our
comparison is \emph{W1 amplitude}: mean absolute deviation of 64 amplitude
quantiles from the per-condition healthy mean; its 16\,kHz-decimated
variant emerged from our own sweep on these folds and is included as the
stronger baseline. Five further classical detectors (appendix,
\emph{Full Detection Baseline Table}) and a
\emph{naive model space} (our chart with Euclidean distance
to the global healthy mean, no metric and no orbit) complete the
classical side. Six one-class deep
detectors run as official implementations via DeepOD at default settings
\citep{ruff2018deep,bergman2020classification,qiu2021neural,shenkar2022anomaly,xu2023fascinating,xu2023deep},
and our own oracle-tuned re-implementations ($^\dagger$, configuration
selected by \emph{test} AUROC) plus USAD \citep{audibert2020usad} bracket
them ($0.878^\dagger$ vs.\ $0.695$ official Deep SVDD), so the
comparison favors neither side. Chronos-T5 \citep{ansari2024chronos}, a
2024 foundation model, runs zero-shot; the comparison with it pits domain
feature engineering plus simple geometry against generic pretrained
embeddings. A plain autoencoder reaches $0.964$ and its
domain-adversarial, condition-invariant version $0.962$, ties with the
dynamics chart, while a swept foundation-model family stays far
lower on this decimated input (appendix, \emph{Foundation Models}).

\begin{table}[t]
\centering
\small
\begin{tabular}{@{}lc@{}}
\toprule
Method (healthy-only training) & LOO AUROC \\
\midrule
\textbf{Ours: augmented chart $+$ metric $+$ orbit} & $\mathbf{0.992\pm0.007}$ \\
W1 amplitude, per-cond, 16\,kHz & $0.971\pm0.009$ \\
Ours: dynamics chart $+$ metric $+$ orbit & $0.969\pm0.031$ \\
W1 amplitude, per-cond, 64\,kHz & $0.957\pm0.032$ \\
Chronos-T5 $+$ kNN, per-cond (2024) & $0.940\pm0.044$ \\
Naive model space & $0.934\pm0.018$ \\
SLAD (ICML'23, official) & $0.903\pm0.122$ \\
Deep SVDD, per-cond$^\dagger$ & $0.901\pm0.089$ \\
\bottomrule
\end{tabular}
\caption{Open-world detection of real damage, leave-one-healthy-unit-out
(mean $\pm$ sd over 6 rotations); representative subset, full table in
the appendix. The augmented chart adds the quantile features of the strongest
classical baseline (chosen on these folds, so exploratory; see text) and wins all six
paired rotations ($+0.021$ mean); the
dynamics-only chart ties that baseline (ahead in 4 of 6, mean difference
$-0.002$) with complementary errors (see text). The model-space claim is
the same-geometry margin of Table~\ref{tab:ablation}, not an absolute
score. ``Official'' =
author-maintained package at default settings; $^\dagger$ = our
re-implementation, augmented and grid-tuned, selected by
test AUROC (an oracle bound favoring the baseline).}
\label{tab:detection}
\end{table}

\begin{table}[t]
\centering
\small
\begin{tabular}{@{}lcc@{}}
\toprule
Variant (LOO) & AUROC & paired \\
\midrule
augmented chart & $0.992$ & --- \\
\quad dynamics chart only & $0.969$ & $+0.023$, 5/6 \\
\quad amplitude block only & $0.967$ & $+0.025$, 6/6 \\
\quad Tyler scatter, augmented & $0.986$ & $+0.006$, 6/6 \\
\midrule
\multicolumn{3}{@{}l}{\emph{classical corners, same chart (full set in
appendix)}} \\
per-cond metric $+$ nn & $0.997$ & --- \\
global Mahalanobis & $0.982$ & \\
\midrule
dynamics chart, $W$(cond), orbit-local & $0.969$ & --- \\
\quad signal chart, same geometry & $0.899$ & $+0.070$, 6/6 \\
\quad carrier chart only & $0.955$ & $+0.014$, 6/6 \\
\quad no whitening & $0.936$ & \\
\quad $W$(cond$\times$unit) & $0.929$ & \\
\bottomrule
\end{tabular}
\caption{Component attribution and same-chart design-space audit
(paired = margin of the block's first row, with win count). Top: the
augmented chart needs both parents; Tyler costs $0.006$. Middle: classical
alternatives on the same chart; the per-condition-metric variant has the
best AUROC ($0.997$) but, under the pre-registered operating-point rule
that decides adoption, a worse deployable operating point than the
augmented chart (FPR/TPR $0.011/0.908$ vs.\ $0.000/0.921$).
Bottom: within the dynamics chart, the same-geometry margin over the
signal chart ($+0.070$, 6/6) is the model-space claim; the chart is the
largest factor and the whitening scope behaves as
Remark~\ref{rem:whiten} predicts.}
\label{tab:ablation}
\end{table}

The dynamics chart reaches $0.969\pm0.031$
(Table~\ref{tab:detection}), a statistical tie with the strongest
classical baseline we could construct: the 16\,kHz amplitude-quantile
detector scores $0.971\pm0.009$, with ours ahead in only 4 of 6 paired
rotations (mean $-0.002$). The errors are complementary: the quantile
detector is steadier on the two heavy-tailed units the
calibration audit flags, and ours is better elsewhere.

The same-geometry comparison isolates the mechanism. Because the geometry does
not depend on the chart's coordinates, the same pipeline can be run on a
signal chart at identical geometry; the model-space chart beats it by
$+0.070$ in all six rotations, and the envelope half adds a small but
uniform $+0.014$ (Table~\ref{tab:ablation}, bottom). This same-geometry
margin, not an absolute score, is the model-space claim.

The pipeline runs on any chart, so the baseline's own features can
serve as added coordinates. Concatenating the 64 quantiles onto the chart
($d{=}109$) yields $0.992\pm0.007$, ahead of the quantile baseline in six
of six paired rotations ($+0.021$) and of either parent in at least five;
because the six folds share training units, this is consistency, not
independent significance. The block and its 16\,kHz decimation were
chosen after the baseline tied our chart on these same folds, so we treat
$0.992$ as exploratory; the dynamics chart was fixed before any Paderborn
run, and the 64\,kHz block gives $0.991$. An exactly affine-equivariant
variant (Tyler scatter) costs $0.006$, because the heavy tails it targets
arise from the held-out unit's own offset (appendix, \emph{Feature
Provenance}).

A design-space audit on the same chart evaluates the classical
alternatives (Table~\ref{tab:ablation}, middle). A nearest-centroid
statistic with per-condition metrics attains the best AUROC
($0.997\pm0.003$, without test-time condition labels) but a worse nested
operating point ($0.011/0.908$), so the pre-registered operating-point
rule keeps the pooled version. The contribution here is the analysis that
chooses among these variants, more than the detector it selects.

No learned baseline surpasses the chart. The 2024 foundation model (Chronos
with per-condition kNN) reaches $0.940$, barely above the naive
model-space distance ($0.934$), which uses no metric and no orbit; the
best official deep detector (SLAD) reaches $0.903$ and oracle-tuned,
augmented, condition-aware Deep SVDD $0.901$, both below it, a pattern
consistent with the evaluated deep one-class detectors being dominated by
the unit shift our whitening absorbs. Feeding our band-limited envelope to
the CNN or to Chronos lowers their scores ($0.787$ vs.\ $0.878$; $0.69$
vs.\ $0.94$), so domain knowledge useful to a closed-form chart does not
automatically help a learned model.

Performance scales with healthy units, not labels. From $k=2$ to $5$
the augmented chart climbs $0.961\to0.977\to0.987\to0.992$ (dynamics-only
$0.844\to0.969$), and the spread across rotations shrinks as well.

At equal accuracy the closed-form pipeline is cheaper, on one CPU under
the identical protocol: fitting the geometry takes $0.034$\,s per rotation
($0.010$\,s dynamics-only) and extracting the chart $3.5$\,ms per window
(about $5.6$\,s for $1{,}600$ training windows), against $54.5$\,s of
training for SLAD, $40.1$\,s for Deep SVDD, and $117.8$\,ms per window for
Chronos, with ${\sim}1.3\times10^4$ state floats against $46$M parameters;
end to end, the gap to the deep detectors is about an order of magnitude.
With 100 training windows it already reaches $0.983$ ($0.949$
dynamics-only), above every baseline's full-data score, though it shares
this sample efficiency with the moment-statistic family. The pipeline has
no seeds (Remark~\ref{rem:gauge}), whereas the deep alternatives swung
by $0.103$.
Under additive noise the ranking inverts, with amplitude now the most
robust family and the dynamics chart degrading fastest (appendix,
\emph{Noise Stress Test}). The
case for the method thus rests on the combination of accuracy,
typing, diagnostics, calibration, and cost.

\textbf{CWRU.} The CWRU rig has one machine, so it isolates the
condition-orbit half of the mechanism (four motor loads; 12\,kHz drive-end
data; healthy training time-disjoint from evaluation). Detection saturates:
AUROC $1.000$ for all three EDM fault locations, condition NMI $0.005$. The
three-class typing on this rig is reported with the on-orbit cell below.

\textbf{Motor.} A public three-phase induction-motor benchmark
\citep{chen2026motor} closes two gaps the bearing rigs leave: every
prior fault is a rolling-element defect, and the quotient is never tested
against a held-out operating condition. It records vibration and stator
currents of a healthy machine and induced electrical and mechanical
faults on a filled $2\times3$ load-speed grid. We hold
out one condition, fit the chart and quotient on healthy windows from
the other five, and run \emph{every} one of the $23$ fault classes
recorded on the full grid (one specimen each); the class list
is the benchmark's own.

The model-space vibration chart detects the held-out-condition fault with
mean AUROC at least $0.996$ ($1.00$ on $22$ of $23$). Amplitude, lacking an
invariance mechanism, is fragile: $0.88$ mean, $0.51$ on
condition-sensitive faults. A foundation-model embedding is fragile too
($0.75$). But the methods that \emph{do} remove the condition match the
chart: a deep autoencoder at $0.995$ and a domain-adversarial network at
$0.999$. The chart is therefore not uniquely accurate here. Its advantage is a
$0.010$\,s closed-form fit against seconds of per-fold training, on the
same condition-only label budget. This is the feasible side of the orbit
boundary: the held-out (load, speed) lies in the span of the seen grid, and the fault's
transverse departure (Prop.~\ref{prop:detect}) exceeds the residual
elevation the quotient leaves on held-out healthy windows (median
residuals: training $5$, held-out healthy $26$, faults $116$). The AUROC
is thus a within-condition ranking, and a global threshold would not
survive the shift. Paderborn shows both sides with a unit
and a condition held out together (24 pairs, neither seen in fitting). On the three 1500\,rpm conditions, near the seen orbit, the
dynamics chart keeps $0.97$ ($0.98$ with only the unit held out); at
900\,rpm, nearly as far from the orbit as the faults, it falls to $0.66$
($0.97$), the confounding Prop.~\ref{prop:death} predicts. Amplitude
quantiles in the same geometry give $1.00$ and $0.84$ (appendix,
\emph{Joint Unit-by-Condition Hold-Out}). These
are rankings, not calibrated thresholds.

\section{The On-Orbit Cell: Impossibility and Physics-Anchored Typing}

On the other side of the boundary the displacement lands on the healthy
family itself, where detection becomes provably impossible unless the
condition is measured.

\begin{proposition}[Impossibility and rescue; formal version
Prop.~A.4]\label{prop:death}
Under the detection target above, let the fault law equal a healthy law
at some admissible condition (for a mean shift this forces
$\lambda_\perp(d_f)=0$).
If $c$ is unobserved, every test of level at most $\alpha$ over the whole
healthy family has power at most $\alpha$. If $c$ is measured, the fault
is detectable whenever $d_f\neq0$, with AUROC $h_d(\|Wd_f\|^2)$.
\end{proposition}

The boundary is continuous: a fault law within total variation
$\varepsilon$ of the healthy family's hull has power at most
$\alpha+\varepsilon$ (Remark~A.2). The constructed on-orbit ghost R4
(Table~\ref{tab:synth}, $\rho=0.99$) realizes this boundary. A fixed
unit is different: with a full-rank $\Sigma_U$ every displacement is
explained by some healthy unit, so it needs its own reference
(see XJTU-SY).

The typing sub-task meets a parallel collapse. How much direction-only
class information survives depends on the angles between the $Wd_f$ of different
classes: when those directions collapse, the displacement carries no
class signal beyond its magnitude, which severity variation renders
unreliable, and ours does not type from it. Typing is recovered on the feasible side
by an order-domain mechanism whose null statistics, a sideband-pair bound
and a $\sqrt{M}$ averaging gain, are stated in
Prop.~A.5 and realized in Alg.~\ref{alg:type}.

\begin{algorithm}[t]
\caption{Anchor-set typing at a measured speed}
\label{alg:type}
\begin{algorithmic}[1]
\REQUIRE records of a flagged unit; measured rpm; bearing geometry
(here 6203: BPFO $3.052$, BPFI $4.947$ orders)
\STATE bandpass resonance band; Hilbert envelope; decimate
\STATE per record, compute the envelope spectrum on the \emph{order}
axis $o=f/f_r$, $f_r$ the measured shaft rate; average over records

\STATE $E_O\leftarrow\sum_k \mathrm{pb}(k\,\mathrm{BPFO})$;\quad
$E_I\leftarrow\sum_k \big[\mathrm{pb}(k\,\mathrm{BPFI})
+\min\{\mathrm{pb}(k\,\mathrm{BPFI}{+}1),\mathrm{pb}(k\,\mathrm{BPFI}{-}1)\}\big]$
\STATE type $\leftarrow\arg\max(E_O,E_I)$;\quad margin
$\leftarrow\log_{10}E_I/E_O$
\end{algorithmic}
\end{algorithm}

Algorithm~\ref{alg:type} acts in the cell where the class
directions collapse. The measured condition comes first: dividing frequency by the shaft rate puts the envelope spectrum
on an \emph{order} axis, where the ball-pass frequencies become
speed-invariant constants, so one
anchor set serves every speed. Bearing physics supplies the rest:
which orders to read, and how to read them robustly. At each anchor we score the envelope line as its peak
minus the local median background ($\mathrm{pb}$ in Alg.~\ref{alg:type}),
integrate $\mathrm{pb}$ over harmonics of the outer- and inner-race orders,
type by the larger total, and report the log-energy gap as a margin. Two
design choices protect that margin. An inner-race fault rides the rotating load
zone and modulates at shaft rate, so its true energy appears in
\emph{symmetric} sidebands one order to either side; scoring the pair by its
\emph{minimum} (Prop.~A.5) admits genuine two-sided modulation but
blocks one-sided leakage. And because the line persists across records
while the background fluctuates, averaging the spectra of $M$ records shrinks
the background's random excess as $\sqrt{M}$ (Prop.~A.5), which lifts
borderline units above the noise. The margin then serves as an
abstention score.

Clustering does not recover the fault type: damaged
windows clustered by residual direction give NMI $\approx0.01$ for every
representation, as the class-direction diagnostic predicted
($\cos(\mathrm{OR},\mathrm{IR})=0.97$ between the class means of the
whitened residuals, pooled over conditions and units). Every representation reflects
impacts exciting resonances rather than which ring produces them. This
direction collapse dictates what extra information is required. With
Algorithm~\ref{alg:type}, using bearing geometry and measured speed but no
fault labels, physics-anchored typing reaches 10/11 bearings on full
records (outer race 5/5, inner race 5/6; 8/11 on short windows). Over a 22-bearing single-mode
(OR/IR) pool the least-confident case
is the single error (KI16), so abstaining on it would give $100\%$
selective accuracy at $95.5\%$ coverage, a post-hoc observation rather
than a pre-set threshold. An un-anchored cage fault, out-of-taxonomy
faults, and the documented-weak CWRU ball records all carry lower margins
than the single-mode faults (appendix, \emph{Selective Typing and
Abstention}). Neither choice is redundant:
one-sided sideband scoring drops short-window typing to 7/11, and
coherent averaging lifts two coin-flip units (the $\sqrt{M}$ of Prop.~A.5).

On CWRU, anchoring ball faults at $2{\times}$BSF harmonics with paired
cage-frequency sidebands extends typing to three classes: inner race
12/12, outer race 8/12, ball 4/12, the last at chance. All outer-race
misses and the only ball successes fall on the 0.014\,in records,
documented as lacking classical signatures and contaminated by
looseness-induced shaft-rate modulation \citep{smith2015rolling}.

\section{The Calibration Boundary: Units Are the Currency}

What healthy data can and cannot supply splits cleanly, and the split prices
deployment.

\begin{remark}[What healthy data identifies; formal version Prop.~A.7]\label{rem:ident}
Healthy multi-unit data identifies the condition orbit, the nuisance
metric, the statistic, and its null law, but never a \emph{new} unit's
realized offset. The ensemble detectability of a given displacement is
therefore learnable from healthy data, while a particular new unit's
false-positive rate is not.
\end{remark}

\begin{proposition}[Units are the currency; formal version
Prop.~A.8]\label{prop:units}
Calibrating the population-averaged new-unit false-positive rate to a target $\alpha$ from
$k$ healthy units incurs worst-case error $\Omega(\sqrt{\alpha/k})$
over unit-effect laws (for any number of windows per unit,
even infinite), while in the infinite-window ideal the
per-unit empirical mixture quantile attains $O(\sqrt{\log(1/\delta)/k})$,
the same rate in $k$ at fixed $\alpha$.
\end{proposition}

More windows sharpen estimation but cannot remove the unit-level
floor; only more units bring it down. The bound concerns calibration
accuracy, not false-positive control (a rule that never alarms is off by
exactly $\alpha$), and its upper half covers an idealized rule, not the
deployed one. At $k=5$ and
$\alpha=0.05$ the rate $\sqrt{\alpha/k}$ evaluates to $0.1$; the
proposition fixes this rate, not the magnitude (its universal constant
is small), and a Monte Carlo audit (appendix, \emph{Calibration Audit})
matches both parts: error $\propto
k^{-1/2}$ (fitted slope $-0.425$), flat in window count
(max/min
 $1.15$ from $25$ to $1{,}600$).

The Gaussian idealization is optimistic, and
the appendix's \emph{Calibration Audit} reports by how much. Held-out units are heavier-tailed than
Gaussian: the residual norm-square has var/mean $3.8$, against $\chi^2$'s
$2.0$. So Prop.~\ref{prop:detect}'s AUROC law is optimistic by $+0.027$ on average, and
the nominal-5\% $\chi^2$ threshold realizes FPR
$0.541$. A scaled-$F$ null fitted \emph{in-sample} does no better
($\approx0.53$), because each training unit's offset is absorbed by a
geometry fit on it. The heavy tail lies \emph{between} units, and
calibrating on pooled windows treats them as exchangeable with a new
unit and under-covers: FPR $0.65$ at nominal $5\%$.

Hierarchical conformal prediction prescribes the remedy, treating the
unit rather than the window as the exchangeable object
\citep{dunn2023distribution}; Prop.~\ref{prop:units} supplies the
converse, a lower bound no calibration procedure escapes. The deployable
threshold is therefore a unit-level cross-conformal quantile, with the
geometry refit for each left-out unit. Holding out whole units removes
that optimism: at $\alpha=0.05$, FPR $0.000$ at TPR $0.921$ on the
augmented chart, against $0.000/0.584$ for the dynamics chart (appendix,
\emph{Conformal Calibration and the $\alpha$-Sweep}). The threshold is empirical, not guaranteed: it is
conservative under bearing-wise held-out evaluation, it carries no
finite-sample coverage guarantee, and nothing beyond
Prop.~\ref{prop:units}'s floor is proved about it.

\textbf{XJTU-SY.} Fifteen bearings run to failure (three conditions $\times$
five bearings) \citep{wang2020hybrid} probe
incipient damage. Each runs at a single condition, so no orbit is
traced, and the dataset isolates the per-unit target and
Prop.~\ref{prop:units}'s calibration boundary. The population-level
protocol fails first: with 3--4 training units per condition, nested
thresholds inflate about tenfold on held-out offsets, while
whitening compresses the amplitude direction early degradation moves
along, so the orbit-centered alarm rarely fires
(Props.~A.7, \ref{prop:units}).

The fix is each unit's own run-in history. Self-centering in whitened
coordinates, with a pre-registered robust self-threshold (median
$+\,6$\,MAD, three consecutive exceedances), alarms 14 of 15 bearings,
none inside the assumed-healthy run-in (onset is unannotated, so lead
is measured to end of life), median lead $70.8\%$ of life. The field's kurtosis rule
reaches $39.0\%$, with the chart ahead 11/15. Self-calibrated amplitude
quantiles under the same rule are a statistical tie (chart ahead 6/15,
complementary onsets), so self-calibration does most of the detection
work here. The one miss is a cage failure the dynamics-only variant
catches; across a threshold/run-in sensitivity grid (appendix,
\emph{XJTU-SY Sensitivity Audit}) alarms stay at 14--15 of 15. Anchor-set typing is 11/11 on single-mode bearings (8 outer, 3
inner) for every late-life window. Cage faults have no anchor: one
abstains at near-zero margin, one is mislabeled; we report
margins, not out-of-anchor rejection.

\section{Limitations}

The motor result is within-condition detection of induced faults at a
held-out condition: one specimen per fault cannot show generalization
to unseen specimens, and cross-machine evidence spans bearing and
motor rigs. Run-to-failure bearings each run at one condition, so
XJTU-SY tests the metric and per-unit boundary, not the quotient.
The model assumes additive condition and unit effects (per-condition
metrics absorb their interaction only at seen conditions) and
within-window stationarity. The $\chi^2$ law needs empirical-quantile
correction, and $\Sigma_U$ estimation from few units has no sharp
constant (Props.~A.7, \ref{prop:units}). Typing needs bearing geometry
and a measured speed; tachometer-free estimation is untested.

\section{Conclusion}

This paper asked when model space can strip nuisance without task
labels. The answer comes down to three measurable quantities:
transverse displacement, angular class separation, and condition
observability. Across four benchmarks, the phase diagram they draw
matches the outcomes: closed-form residuals suffice where the theory
predicts feasibility, measured conditions and physics anchors recover
the predicted sub-tasks, and no method survives the infeasible regime.
We expect this diagnose-mechanize-audit procedure to apply in other
settings where nuisance rather than labels sets the limit, such as
multi-site or multi-subject sensing.

\section*{Acknowledgments}

This work was supported by the National Natural Science Foundation of
China (Grant Nos. 62272462 and 62606525) and the Natural Science
Foundation of Jiangsu Province for Distinguished Young Scholars
(Grant No. BK20230045).

\bibliography{refs}

\clearpage
\appendix

\newtheorem{corollary}{Corollary}
\renewcommand{\thecorollary}{A.\arabic{corollary}}
\setcounter{proposition}{0}
\renewcommand{\theproposition}{A.\arabic{proposition}}
\setcounter{lemma}{0}
\renewcommand{\thelemma}{A.\arabic{lemma}}
\setcounter{assumption}{0}
\renewcommand{\theassumption}{A.\arabic{assumption}}
\setcounter{remark}{0}
\renewcommand{\theremark}{A.\arabic{remark}}

\allowdisplaybreaks
\setlength{\parskip}{0.5\baselineskip plus 2pt}
\newcommand{\pt}[1]{\par\noindent\emph{#1}\enspace\ignorespaces}

\setcounter{topnumber}{3}
\setcounter{totalnumber}{5}
\renewcommand{\topfraction}{0.95}
\renewcommand{\textfraction}{0.03}
\renewcommand{\floatpagefraction}{0.7}

\section{Technical Appendix: Formal Statements and Full Proofs}

\subsection{Notation, Detection Targets, and Standing Assumptions}

Throughout, $\theta\in\mathbb{R}^d$ follows the generative model
Eq.~(1) of the main paper. We write $\Sigma_{tot}=\Sigma_U+\Sigma_n\succ0$ for
the total nuisance covariance of a new unit,
$W=\Sigma_{tot}^{-1/2}$, $\{(\lambda_j,v_j)\}_{j=1}^d$ for the
eigenpairs of $\Sigma_{tot}$, and $z_j=v_j^\top\theta$. The condition
centroids are $\{\mu_c\}_{c\in\mathcal{C}}$ and $V$ is the span of
their differences (the orbit direction space), with $r=\dim V$. $\chi^2_d$ and $\chi'^2_d(\lambda)$ denote the central and
noncentral chi-square laws. Table~\ref{tab:notation} collects the
symbols.

\paragraph{Detection targets.} Call a condition \emph{admissible} if it
was observed in training or if its centroid lies in the affine span
$\mu_{c_0}+V$ of the observed centroids, and write $\bar{\mathcal{C}}$
for the admissible set. Let $P_c$ be the law of a healthy window at
condition $c$ from a randomly drawn new unit; under
Assumption~\ref{ass:gauss} below, $P_c=\mathcal{N}(\mu_c,\Sigma_{tot})$.
The \emph{population target}, which every cell of the feasibility map
uses, requires a test $\phi$ to satisfy
$\sup_{c\in\bar{\mathcal{C}}}\mathbb{E}_{P_c}\phi\le\alpha$ when the
condition is unobserved (and $\mathbb{E}_{P_c}\phi\le\alpha$ at the
measured $c$ otherwise), and measures power averaged over a randomly
drawn new unit. The \emph{per-unit target} instead requires the level to
hold for the realized offset of the unit under test. It is treated in
Prop.~\ref{propA:death}(iii) and Prop.~\ref{propA:ident}; XJTU-SY meets
it with each bearing's own run-in data. Prop.~\ref{propA:units} and the
map's calibration bracket concern the false-positive rate averaged over
new units.

\begin{table}[h]
\centering
\small
\begin{tabular}{@{}lp{6.0cm}@{}}
\toprule
Symbol & Meaning \\
\midrule
$\varphi$, $\theta$, $d$ & chart map, chart of a window, its dimension ($45$ dynamics, $109$ augmented) \\
$h$, $F$ & health state ($0$ healthy), set of fault types \\
$c$, $\mathcal{C}$, $\bar{\mathcal{C}}$ & operating condition, observed and admissible conditions \\
$u$, $\mathcal{U}$ & physical unit \\
$m(h,c,u)$, $\eta$ & mean chart, estimation noise (Eq.~(1)) \\
$\delta_c$, $\delta_u$ & condition effect, unit offset \\
$\mu_c$ & condition centroid $\mu_0+\delta_c$ \\
$\Sigma_n$, $\Sigma_U$, $\Sigma_{tot}$ & noise, unit-effect, and total nuisance covariance \\
$W$, $\hat\Sigma$ & invariance metric $\Sigma_{tot}^{-1/2}$, its estimate \\
$V$, $r$, $P_{WV}$ & orbit span, its dimension, projector onto $WV$ \\
$d_f$ & fault displacement $m(f,c,u)-m(0,c,u)$ \\
$\rho$, $\lambda_\perp$ & inside-fraction, transverse noncentrality (Eq.~(2)) \\
$s$, $q$ & deployed score $\min_c\|W(\theta-\mu_c)\|$, projected statistic (Cor.~\ref{corA:quot}) \\
$h_d$ & AUROC law $\lambda\mapsto P(\chi'^2_d(\lambda)>\chi^2_d)$ \\
$k$, $n$, $\alpha$ & healthy units, windows per unit, target false-positive rate \\
$K$, $M$, $\mathrm{pb}$ & background bins, averaged records, peak minus local-median background (Alg.~2) \\
\bottomrule
\end{tabular}
\caption{Notation. Equation and algorithm numbers refer to the main
paper.}
\label{tab:notation}
\end{table}

\begin{assumption}[Gaussian nuisance]\label{ass:gauss}
Under $H_0$ the residual of a new unit at a known condition is
$\nu=\delta_u+\eta\sim\mathcal{N}(0,\Sigma_{tot})$; a fault adds a
deterministic mean shift $d$.
\end{assumption}

\begin{assumption}[Estimated geometry]\label{ass:geom}
Means, centroids, and covariances appearing in the statistic are the
standard empirical quantities computed on a fixed healthy window set;
population statements treat them at their limits.
\end{assumption}

\begin{assumption}[Background model for anchors]\label{ass:bg}
Within the local neighborhood of an anchor, the $K$ background
periodogram bins are independent $\mathrm{Exp}(\mu_{loc})$; averaging
$M$ independent spectra replaces each bin by a
$\Gamma(M,\mu_{loc}/M)$ variable. Line bins are independent of the
background.
\end{assumption}

\begin{figure}[t]
\centering
\includegraphics[width=0.95\columnwidth]{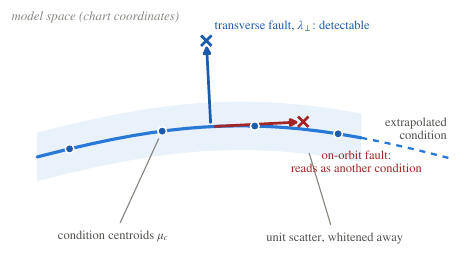}
\caption{The geometry behind the feasibility map. Healthy windows across
operating conditions trace an orbit of condition centroids $\mu_c$ in
model space, wrapped in unit-to-unit scatter that whitening discounts. A
fault whose whitened displacement is transverse to the orbit is
detectable at a rate set by $\lambda_\perp$ (Prop.~A.2); a displacement
landing on the healthy family reads as another operating condition and
is undetectable
unless the condition is measured (Prop.~A.4). Beyond the seen span the
orbit is extrapolated, and a new condition there is confounded with a
fault.}
\label{figA:geometry}
\end{figure}

Figure~\ref{figA:geometry} sketches the objects these assumptions govern.

\subsection{An Equivariance Lemma}

\begin{lemma}[Affine equivariance of empirical geometry]\label{lem:equiv}
Let $T(\theta)=A\theta+b$ with $A$ invertible, applied to every window.
Then empirical means and centroids map as $\mu\mapsto A\mu+b$,
empirical covariances as $\Sigma\mapsto A\Sigma A^\top$, and for any
window $\theta$ and centroid $\mu$,
\begin{equation*}
(T\theta-T\mu)^\top (A\Sigma A^\top)^{-1}(T\theta-T\mu)
=(\theta-\mu)^\top\Sigma^{-1}(\theta-\mu).
\end{equation*}
\end{lemma}

\begin{proof}
Linearity of the empirical mean and centering give
\begin{align*}
\tfrac1n\sum_i(A\theta_i+b)&=A\mu+b,\\
\tfrac1n\sum_i A(\theta_i-\mu)(\theta_i-\mu)^\top A^\top&=A\Sigma A^\top .
\end{align*}
For the quadratic form,
\begin{equation*}
(A\Sigma A^\top)^{-1}=A^{-\top}\Sigma^{-1}A^{-1},
\qquad T\theta-T\mu=A(\theta-\mu);
\end{equation*}
substituting, the inner factors $A^\top A^{-\top}$ and $A^{-1}A$
cancel.
\end{proof}

\subsection{Proposition A.1 (Whitening Scope, Formal)}

\begin{proposition}\label{propA:whiten}
Let Assumption~\ref{ass:gauss} hold, let $d\ge2$, and consider testing
$H_0:\theta\sim\mathcal{N}(0,\Sigma_{tot})$ against
$H_\tau:\theta=\nu+d$ with $d\sim\mathcal{N}(0,(\tau^2/d)I)$
independent of $\nu$. Then:
\emph{(i)} the likelihood ratio is a monotone function of
$t_\tau(\theta)=\sum_j g_\tau(\lambda_j)\,z_j^2$ with
\begin{equation*}
g_\tau(\lambda)=\frac{\tau^2/d}{\lambda(\lambda+\tau^2/d)},
\end{equation*}
which is positive and strictly decreasing in $\lambda$;
\pt{(ii)} as $\tau\to\infty$, $t_\tau$ converges, uniformly on
compact sets and monotonically in its induced ordering, to the
Mahalanobis statistic $\theta^\top\Sigma_{tot}^{-1}\theta$;
\pt{(iii)} the noise-whitened statistic
$N(\theta)=\theta^\top\Sigma_n^{-1}\theta$ induces the same ordering as
the diffuse-limit optimum if and only if $\Sigma_U\propto\Sigma_n$; for
finite $\tau$, order-equivalence forces $\Sigma_n$ and $\Sigma_{tot}$
to commute with $n_j^{-1}\propto g_\tau(\lambda_j)$ on a common
eigenbasis, and under $\Sigma_U\propto\Sigma_n$ it additionally forces
the spectrum of $\Sigma_{tot}$ to be degenerate.
\end{proposition}

\begin{proof}
\emph{(i)} Marginalizing $d$ under $H_\tau$ gives
$\theta\sim\mathcal{N}(0,\Sigma_{tot}+(\tau^2/d)I)$. The log
likelihood ratio is
\begin{equation*}
\log\frac{p_\tau}{p_0}(\theta)
=\tfrac12\,\theta^\top\!\big[\Sigma_{tot}^{-1}
-(\Sigma_{tot}+(\tau^2/d)I)^{-1}\big]\theta+\mathrm{const}.
\end{equation*}
Both matrices are diagonalized by $\{v_j\}$, with combined eigenvalues
\begin{equation*}
\frac1{\lambda_j}-\frac1{\lambda_j+\tau^2/d}
=\frac{\tau^2/d}{\lambda_j(\lambda_j+\tau^2/d)}=g_\tau(\lambda_j)>0 ,
\end{equation*}
and $g_\tau'(\lambda)<0$ by inspection.
\pt{(ii)} As $\tau\to\infty$,
\begin{equation*}
g_\tau(\lambda)=\lambda^{-1}\big(1+\lambda d/\tau^2\big)^{-1}
\;\uparrow\;\lambda^{-1},
\end{equation*}
uniformly
for $\lambda$ in the (compact, positive) spectrum; hence
$t_\tau\to\theta^\top\Sigma_{tot}^{-1}\theta$ uniformly on compact
sets, and for any pair with strictly different Mahalanobis values the
ordering under $t_\tau$ agrees for all large $\tau$.
\pt{(iii)} Two positive-semidefinite quadratic forms on
$\mathbb{R}^d$, $d\ge2$, induce the same ordering iff they are
proportional: equality of orderings forces equality of sublevel-set
families, homogeneity forces the level relabeling to be linear, and two
quadratic forms with identical level sets are proportional. Applying
this to $N$ and the diffuse-limit optimum,
\begin{align*}
\Sigma_n^{-1}\propto\Sigma_{tot}^{-1}
&\iff\Sigma_{tot}\propto\Sigma_n\\
&\iff\Sigma_U=\Sigma_{tot}-\Sigma_n\propto\Sigma_n
\end{align*}
(the proportionality constant exceeding one ensures positive
semidefiniteness). For finite
$\tau$, proportionality $\Sigma_n^{-1}=c\,M_\tau$ forces $\Sigma_n$ and
$\Sigma_{tot}$ to commute and, writing $n_j$ for the eigenvalues of
$\Sigma_n$ on the common basis, $n_j^{-1}=c\,g_\tau(\lambda_j)$. If
moreover $\Sigma_U\propto\Sigma_n$, then $\lambda_j=(1+\gamma)n_j$ and
the requirement becomes
\begin{equation*}
(1+\gamma)\big((1+\gamma)n_j+\tau^2/d\big)\,\tfrac{d}{c\tau^2}=1
\quad\text{for all }j,
\end{equation*}
which forces all $n_j$ equal.
\end{proof}

\begin{remark}
In $d=1$ every positive weight induces the same ordering, so the
comparison is vacuous; this is why the proposition requires $d\ge2$. The
practical content of \emph{(iii)} is directional, not pathological:
when unit variation is anisotropic relative to estimation noise (the
generic case), no rescaling of the noise metric reproduces the optimal
ordering. A second reason to read the optimality directionally: the
diffuse prior $\mathcal{N}(0,(\tau^2/d)I)$ is isotropic in the chart's
particular coordinates, so while the statistic it selects is
gauge-invariant up to the shrinkage perturbation bounded in
Prop.~A.6, the criterion that selects it is
coordinate-dependent.
\end{remark}

\subsection{Proposition A.2 (Transverse Detectability)}

\begin{lemma}[MLR of the noncentral family]\label{lem:mlr}
The family $\{\chi'^2_d(\lambda)\}_{\lambda\ge0}$ has monotone
likelihood ratio in $x$: for $\lambda_2>\lambda_1$,
$f_{\lambda_2}(x)/f_{\lambda_1}(x)$ is nondecreasing in $x$. This is
classical \citep[\S3.4]{lehmann2005testing}; we include a short proof
for completeness.
\end{lemma}

\begin{proof}
The noncentral density is a Poisson mixture,
\begin{align*}
f_\lambda(x)&=\sum_{k\ge0}\pi_k(\lambda)f_{d+2k}(x),\\
\pi_k(\lambda)&=e^{-\lambda/2}(\lambda/2)^k/k! ,
\end{align*}
with $f_m$ the central $\chi^2_m$ density. Since
$f_{d+2k}(x)=f_d(x)\,x^k\,\Gamma(d/2)/\big(2^k\Gamma(d/2+k)\big)$, we
may write $f_\lambda(x)=f_d(x)\sum_k a_k(\lambda)x^k$ with
$a_k(\lambda)\ge0$. The coefficient ratios
\begin{equation*}
\frac{a_k(\lambda_2)}{a_k(\lambda_1)}
=e^{-(\lambda_2-\lambda_1)/2}(\lambda_2/\lambda_1)^k
\end{equation*}
are increasing in $k$. (For $\lambda_1=0$ the ratio
$f_{\lambda_2}/f_0=\sum_k a_k(\lambda_2)x^k$ has nonnegative
coefficients and is nondecreasing directly; alternatively let
$\lambda_1\downarrow0$.) For two power series
with nonnegative coefficients and increasing coefficient ratios, the
ratio of the sums is nondecreasing in $x$: with
$R(x)=\sum_k b_kx^k/\sum_k a_kx^k$,
\begin{multline*}
R'(x)\cdot\Big(\sum\nolimits_k a_kx^k\Big)^2\\
=\sum_{j<k}(k-j)\,a_ja_k\,x^{j+k-1}
\Big(\frac{b_k}{a_k}-\frac{b_j}{a_j}\Big)\ \ge 0 .
\end{multline*}
\end{proof}

\begin{proposition}\label{propA:detect}
Under Assumption~\ref{ass:gauss}, let $r=W(\theta-\mu_c)$ be the
known-condition whitened residual, and let the displacement be purely
transverse, $P_{WV}Wd=0$, so that $\lambda_\perp=\|Wd\|^2$. Then
$\|r\|^2\sim\chi^2_d$ under $H_0$ and
$\|r\|^2\sim\chi'^2_d(\lambda_\perp)$ under the fault. For independent
$X_\lambda\sim\chi'^2_d(\lambda)$ and $X_0\sim\chi^2_d$, the map
$\lambda\mapsto\mathrm{AUROC}(\lambda)=P(X_\lambda>X_0)$ is strictly
increasing, and
\begin{equation*}
\mathrm{AUROC}(\lambda)\;\approx\;
\Phi\!\Big(\frac{\lambda}{2\sqrt{d+\lambda}}\Big).
\end{equation*}
\end{proposition}

\begin{proof}
The distributional statements are immediate from
Assumption~\ref{ass:gauss}: in whitened coordinates the null residual
is standard normal, and the centered fault residual is standard normal
with mean $Wd$, whose squared norm is $\lambda_\perp$ by
transversality. By Lemma~\ref{lem:mlr} the
family is stochastically increasing in $\lambda$:
$P(X_{\lambda_2}>t)\ge P(X_{\lambda_1}>t)$ for all $t$, strictly on a
set of positive measure. Conditioning on $X_0$,
$\mathrm{AUROC}(\lambda)=\mathbb{E}\big[P(X_\lambda>X_0\mid
X_0)\big]$ is therefore strictly increasing. For the approximation,
match first and second moments,
\begin{equation*}
\mathbb{E}X_\lambda=d+\lambda,\qquad
\mathrm{Var}\,X_\lambda=2d+4\lambda,
\end{equation*}
so $X_\lambda-X_0$ is approximately normal with mean $\lambda$ and
variance $2d+(2d+4\lambda)=4(d+\lambda)$, giving
\begin{equation*}
P(X_\lambda-X_0>0)\approx\Phi\big(\lambda/(2\sqrt{d+\lambda})\big).
\end{equation*}
\end{proof}

\paragraph{General displacements and the projected statistic.}
For a general displacement the known-condition noncentrality is
$\|Wd\|^2=\|P_{WV}Wd\|^2+\lambda_\perp$: the on-orbit part adds power
only while the condition is known, because an unobserved admissible
condition can reproduce it (Prop.~\ref{propA:death}). Projecting the
orbit span out removes that part from the statistic itself.

\begin{corollary}[Projected statistic]\label{corA:quot}
Under Assumption~\ref{ass:gauss}, let
\begin{equation*}
q(\theta)=\|(I-P_{WV})W(\theta-\mu_c)\|^2 .
\end{equation*}
\emph{(i)} $q$ takes the same value for every admissible
$c\in\bar{\mathcal{C}}$, so it needs no condition label.
\pt{(ii)} At every admissible condition $q\sim\chi^2_{d-r}$ under $H_0$,
and $q\sim\chi'^2_{d-r}(\lambda_\perp(d))$ under a fault with mean shift
$d$, whatever $\rho(d)$. The test that rejects when $q$ exceeds the
$(1-\alpha)$ quantile of $\chi^2_{d-r}$ therefore meets the population
target uniformly over $\bar{\mathcal{C}}$, and its power exceeds
$\alpha$ if and only if $\lambda_\perp(d)>0$.
\pt{(iii)} The deployed score over the observed centroids satisfies
\begin{equation*}
s(\theta)^2=q(\theta)+\min_{c\in\mathcal{C}}\|P_{WV}W(\theta-\mu_c)\|^2
\;\ge\;q(\theta),
\end{equation*}
so a longitudinal component, or a window assigned to the wrong nearest
centroid, can only raise $s$ above $q$.
\end{corollary}

\begin{proof}
\emph{(i)} For admissible $c,c'$ the difference $\mu_c-\mu_{c'}$ lies
in $V$, so $W(\mu_c-\mu_{c'})\in WV$ is annihilated by $I-P_{WV}$.
\pt{(ii)} Write $\theta=\mu_c+\nu+d$ with $W\nu\sim\mathcal{N}(0,I_d)$.
Since $W$ is invertible, $WV$ has dimension $r$ and $I-P_{WV}$ is the
orthogonal projector onto a subspace of dimension $d-r$; hence
$\|(I-P_{WV})W\nu\|^2\sim\chi^2_{d-r}$, and the mean
$(I-P_{WV})Wd$ makes the law noncentral with parameter
\begin{equation*}
\|(I-P_{WV})Wd\|^2=\|Wd\|^2-\|P_{WV}Wd\|^2=\lambda_\perp(d).
\end{equation*}
By (i) the null law is the same at every admissible condition, which
gives uniform validity. Power equals $\alpha$ at $\lambda_\perp=0$ and
is strictly increasing in $\lambda_\perp$ by Lemma~\ref{lem:mlr} with
$d-r$ degrees of freedom.
\pt{(iii)} For each $c$, Pythagoras in the decomposition
$WV\oplus(WV)^\perp$ gives
\begin{align*}
\|W(\theta-\mu_c)\|^2&=\|(I-P_{WV})W(\theta-\mu_c)\|^2\\
&\quad+\|P_{WV}W(\theta-\mu_c)\|^2 ,
\end{align*}
and the first term equals $q(\theta)$ for every $c$ by (i); minimize
over $c$.
\end{proof}

The corollary is stated for the population geometry. With estimated
geometry, parts (i) and (iii) hold exactly when $V$ is the span of the
fitted centroid differences and the same $\hat W$ is used: on Paderborn
the four fitted centroids give the same $q$ to $4\times10^{-12}$, and the
decomposition in (iii) holds to $5\times10^{-12}$. The laws in (ii)
then hold only approximately, which is why the deployed threshold is
calibrated empirically. At $d=45$, $r=3$ the laws $\chi'^2_{d-r}$ and
$\chi'^2_d$ give AUROCs within $0.01$ of each other, and the Monte Carlo
sweep below plots each arm against its own law.

\paragraph{Between sufficiency and impossibility.}
Corollary~\ref{corA:quot} shows that $\lambda_\perp>0$ suffices for
detection under the population target, and Prop.~\ref{propA:death}(i)
shows that a fault law equal to a healthy law at an admissible condition
makes it impossible. For a Gaussian mean shift the two conditions meet
when every point of the affine span $\mu_{c_0}+V$ is the centroid of an
admissible condition, the worst case the target guards against: then
$\lambda_\perp(d)=0$ if and only if $\mu_c+d$ is such a centroid. A
fault that also changes the noise law can fall between them, with
$\lambda_\perp=0$ but no matching healthy law, and neither statement
decides it.

\subsection{Proposition A.3 (Distance to Orbit)}

\begin{proposition}\label{propA:dist}
Let $s(\theta)=\min_{c}\|W(\theta-\mu_c)\|$ and
$\Delta_{\min}=\min_{c\neq c'}\|W(\mu_c-\mu_{c'})\|$. Then \emph{(i)}
$s$ is a function of the centroid \emph{set} only, unchanged under any
permutation or relabeling of $\mathcal{C}$; \pt{(ii)} if the true
condition is $c$ and $\|W(\theta-\mu_c)\|<\Delta_{\min}/2$, the
minimizer is unique and equals $c$.
\end{proposition}

\begin{proof}
\emph{(i)} is immediate from the definition. For \emph{(ii)}, let
$c'\neq c$. By the triangle inequality,
\begin{align*}
\|W(\theta-\mu_{c'})\|
&\ge \|W(\mu_c-\mu_{c'})\| - \|W(\theta-\mu_c)\|\\
&> \Delta_{\min}-\Delta_{\min}/2=\Delta_{\min}/2\\
&> \|W(\theta-\mu_c)\| .
\end{align*}
\end{proof}

Empirically the assignment is often wrong and detection does not care.
On Paderborn the minimizer matches the true condition for $0.75$ of
healthy and $0.53$ of damaged windows (means over the six rotations),
while the AUROC is that of the deployed score: by \emph{(i)} the score
never needs the label, and the invariance metric already performs part
of the quotient.

\subsection{Proposition A.4 (Impossibility and Rescue)}

\begin{proposition}\label{propA:death}
Let $c$ be the condition of the unit under test and $P_1$ the fault law.
\emph{(i)} \emph{Population target, $c$ unobserved.} Let
$\mathcal{H}_0=\{P_{c'}:c'\in\bar{\mathcal{C}}\}$. If
$P_1\in\mathcal{H}_0$, every test $\phi$ with
$\sup_{P\in\mathcal{H}_0}\mathbb{E}_P\phi\le\alpha$ satisfies
$\mathbb{E}_{P_1}\phi\le\alpha$. Under Assumption~\ref{ass:gauss}, a
mean-shift fault $P_1=\mathcal{N}(\mu_c+d_f,\Sigma_{tot})$ lies in
$\mathcal{H}_0$ if and only if $\mu_c+d_f$ is the centroid of an
admissible condition, and then $\lambda_\perp(d_f)=0$.
\pt{(ii)} \emph{Population target, $c$ measured.} The null is the
single law $P_c=\mathcal{N}(\mu_c,\Sigma_{tot})$; the fault law
$\mathcal{N}(\mu_c+d_f,\Sigma_{tot})$ is distinguishable from it if and
only if $d_f\neq0$, and the known-condition residual
$\|W(\theta-\mu_c)\|^2$ attains $\mathrm{AUROC}=h_d(\|Wd_f\|^2)$.
\pt{(iii)} \emph{Per-unit target.} If the level must hold for the
realized offset of an unidentified unit at the measured condition $c$,
the null becomes
$\mathcal{H}_0^c=\{\mathcal{N}(m',\Sigma_n):m'\in\mathcal{M}_c\}$ with
mean set
\begin{equation*}
\mathcal{M}_c=\{m(0,c,u'):(c,u')\in\mathrm{supp}\,\pi\}
\end{equation*}
for a nuisance prior $\pi$, assumed closed (for a condition-independent
Gaussian unit effect $\delta_u\sim\mathcal{N}(0,\Sigma_U)$, whose support
is $\mathrm{range}(\Sigma_U)$, it is the affine translate
$\mu_c+\mathrm{range}(\Sigma_U)$ of the unit-effect span). The fault law
$\mathcal{N}(m(f,c,u),\Sigma_n)$ is distinguishable from
$\mathcal{H}_0^c$ if and only if $m(f,c,u)\notin\mathcal{M}_c$; with
full-rank $\Sigma_U$, $\mathcal{M}_c=\mathbb{R}^d$ and no displacement
is detectable without a reference for that unit.
\end{proposition}

\begin{proof}
\emph{(i)} By hypothesis $P_1\in\mathcal{H}_0$, so
\begin{equation*}
\mathbb{E}_{P_1}\phi\le\sup_{P\in\mathcal{H}_0}\mathbb{E}_P\phi\le\alpha :
\end{equation*}
the power of any valid test cannot exceed its size, which
is the two-point argument in composite form; no Gaussianity is used
beyond membership of $P_1$ in the composite null, so this part holds
for any noise law. Gaussian location families with common covariance are
equal iff their means are equal, so the mean-shift fault lies in
$\mathcal{H}_0$ iff $\mu_c+d_f=\mu_{c'}$ for some admissible $c'$. Both
centroids then lie in the affine span $\mu_{c_0}+V$, so
$d_f=\mu_{c'}-\mu_c\in V$, $Wd_f\in WV$, $\rho(d_f)=1$, and
$\lambda_\perp(d_f)=0$.
\pt{(ii)} Equal-covariance Gaussians are equal iff their means are
equal. The residual $W(\theta-\mu_c)$ is $\mathcal{N}(0,I_d)$ under the
null and $\mathcal{N}(Wd_f,I_d)$ under the fault, so the argument of
Prop.~\ref{propA:detect} applies with noncentrality $\|Wd_f\|^2$;
transversality is not needed once the condition is known.
\pt{(iii)} As in (ii), $P_1\in\mathcal{H}_0^c$ iff
$m(f,c,u)=m(0,c,u')$ for some $u'$, i.e., iff
$d_f=m(0,c,u')-m(0,c,u)$ for some $u'$, and then (i)'s argument bounds
the power by $\alpha$. For the converse let $m_f=m(f,c,u)\notin
\mathcal{M}_c$ (with $\Sigma_n\succ0$). Since $\mathcal{M}_c$ is closed,
\begin{equation*}
\Delta=\inf_{m'\in\mathcal{M}_c}\|\Sigma_n^{-1/2}(m'-m_f)\|>0.
\end{equation*}
Reject when $T=\|\Sigma_n^{-1/2}(\theta-m_f)\|^2$ falls below the
$\alpha$-quantile $t_\alpha$ of $\chi'^2_d(\Delta^2)$. Under a null law
with mean $m'\in\mathcal{M}_c$, $T$ is noncentral $\chi^2_d$ with
noncentrality $\|\Sigma_n^{-1/2}(m'-m_f)\|^2\ge\Delta^2$; the
noncentral chi-square law is stochastically increasing in its
noncentrality, so the rejection probability is at most $\alpha$
uniformly over $\mathcal{H}_0^c$. Under the fault $T\sim\chi^2_d$, which
is stochastically strictly smaller than $\chi'^2_d(\Delta^2)$, so the
power exceeds $\alpha$.
\end{proof}

\begin{remark}[Approximate impossibility]\label{rem:approx}
Exact coincidence is not required for the boundary to bind. Suppose
$\inf_{P\in\mathrm{conv}(\mathcal{H}_0)}\mathrm{TV}(P_1,P)
=\varepsilon$. For any test $\phi$ of level $\alpha$ and any
$P\in\mathrm{conv}(\mathcal{H}_0)$ (mixtures of nulls also satisfy the
level constraint),
\begin{equation*}
\mathbb{E}_{P_1}\phi\le\mathbb{E}_{P}\phi+\mathrm{TV}(P_1,P)
\le\alpha+\mathrm{TV}(P_1,P);
\end{equation*}
taking the infimum gives power at most
$\alpha+\varepsilon$. The phase boundary is therefore exact when the
fault law lies in the healthy family's hull, degrading continuously
near it at the rate quantified by Prop.~A.2's noncentrality law; a
vanishing transverse component marks this regime when the traversed
conditions fill the orbit span.
\end{remark}

\subsection{Proposition A.5 (Typing Margins, Formal)}

\begin{proposition}\label{propA:anchor}
Let Assumption~\ref{ass:bg} hold with $K$ background bins. \emph{(i)}
For a single spectrum, the background maximum $M_K$ satisfies
$P(M_K\le t)=(1-e^{-t/\mu_{loc}})^K$ exactly, so its $q$-quantile is
\begin{align*}
t_q&=-\mu_{loc}\ln\big(1-q^{1/K}\big)\\
&=\mu_{loc}\big[\ln K-\ln(-\ln q)\big]+O(K^{-1}).
\end{align*}
\pt{(ii)} After averaging $M$ spectra, for any $\alpha\in(0,1)$ the
$(1-\alpha)$-quantile of the background maximum is at most
$\mu_{loc}(1+\varepsilon^*)$ where $\varepsilon^*$ solves
$M\,h(\varepsilon)=\ln(K/\alpha)$ with
$h(\varepsilon)=\varepsilon-\ln(1+\varepsilon)$; in particular
$\varepsilon^*\le2\sqrt{\ln(K/\alpha)/M}$ whenever
$\ln(K/\alpha)\le M/2$. Line means are unchanged by averaging.
\pt{(iii)} Let a sideband pair have clean statistics $(a_+,a_-)$ and
let contamination add an arbitrary nonnegative quantity to at most one
side. Then the contaminated pair statistic
$\min(\cdot,\cdot)$ lies between $\min(a_+,a_-)$ and
$\max\!\big(\min(a_+,a_-),\,a_{\mathrm{clean}}\big)$, where
$a_{\mathrm{clean}}$ is the uncontaminated side; in particular it never
exceeds the value justified by the clean side.
\end{proposition}

\begin{proof}
\emph{(i)} is the exact distribution of the maximum of $K$ independent
exponentials; expanding
\begin{equation*}
q^{1/K}=e^{(\ln q)/K}=1+(\ln q)/K+O(K^{-2})
\end{equation*}
gives the stated quantile.
\pt{(ii)} Each averaged bin is $\Gamma(M,\mu_{loc}/M)$, with Chernoff
bound
\begin{equation*}
P\big(\bar B>\mu_{loc}(1+\varepsilon)\big)\le e^{-M\,h(\varepsilon)} .
\end{equation*}
A union bound over $K$ bins makes the
right-hand side $\alpha$ when $M\,h(\varepsilon)=\ln(K/\alpha)$. Since
$h(\varepsilon)\ge\varepsilon^2/4$ for $0<\varepsilon\le\tfrac32$, and
$\ln(K/\alpha)\le M/2$ forces $\varepsilon^*\le\tfrac32$, the stated
bound on $\varepsilon^*$ follows on that domain. Averaging is linear, so
line means are unchanged.
\pt{(iii)} Without loss of generality let contamination $c\ge0$ fall
on the $+$ side:
\begin{align*}
\min(a_++c,\,a_-)&\ge\min(a_+,a_-),\\
\min(a_++c,\,a_-)&\le a_-=a_{\mathrm{clean}} .
\end{align*}
\end{proof}

\subsection{Proposition A.6 (Gauge Invariance)}

\begin{proposition}\label{propA:gauge}
Let the pipeline be: standardize on a fixed healthy window set; whiten
by the empirical $\hat\Sigma$; form centroids $\mu_c$; output
$s(\theta)=\min_c\|W(\theta-\mu_c)\|$. Then for any invertible affine
$T(\theta)=A\theta+b$ applied to all windows,
$s'(T\theta)=s(\theta)$ pointwise. For the shrinkage statement, let
$B$ be the effective linear map between the two standardized coordinate
systems ($B=D'^{-1}AD$, with $D,D'$ the diagonal scalings of the two
standardizations), and write $\hat\Sigma$ for the empirical covariance in
the original standardized coordinates. Fix a common shrinkage intensity
$\beta\in(0,1]$ and set
$\hat\Sigma_\beta=(1-\beta)\hat\Sigma+\beta\,
\tfrac{\mathrm{tr}\hat\Sigma}{d}I$, the Ledoit--Wolf form at a fixed
intensity. The scores are equal if
$BB^\top$ is a positive multiple of $I$, and for general $B$, at this
common fixed intensity,
\begin{multline*}
\big|s'^2-s^2\big|
\;\le\;\beta\,\big\|\hat\Sigma_\beta'^{-1}\big\|\cdot
\big\|B^{-\top}\hat\Sigma_\beta^{-1}B^{-1}\big\|\\
\cdot\|\Delta\|\cdot\max_c\|B(\theta-\mu_c)\|^2,
\end{multline*}
where $\Delta=\tfrac{\mathrm{tr}(B\hat\Sigma B^\top)}{d}I-
\tfrac{\mathrm{tr}\hat\Sigma}{d}BB^\top$, $\theta$ and $\mu_c$ are the
original standardized window and centroids, and $\hat\Sigma_\beta'$ is the
shrunk estimate computed in the transformed coordinates.
\end{proposition}

\begin{proof}
The unshrunk case is Lemma~\ref{lem:equiv} applied to each term of the
minimum; the minimum of pointwise-equal quantities is equal. For the
shrunk case, work in the two standardized coordinate systems, in which
the transformed windows are $B\theta$ up to a translation. The equivariant
image of $\hat\Sigma_\beta$ and the quantity the pipeline actually
computes are
\begin{align*}
B\hat\Sigma_\beta B^\top
&=(1-\beta)B\hat\Sigma B^\top
+\beta\tfrac{\mathrm{tr}\hat\Sigma}{d}BB^\top,\\
\hat\Sigma_\beta'
&=(1-\beta)B\hat\Sigma B^\top
+\beta\tfrac{\mathrm{tr}(B\hat\Sigma B^\top)}{d}I ;
\end{align*}
their difference is $\beta\Delta$, which vanishes iff
$BB^\top=\tfrac{\mathrm{tr}(B\hat\Sigma B^\top)}{\mathrm{tr}
\hat\Sigma}\,I$; exact invariance follows. The quadratic-form deviation
then follows from the
resolvent identity $X^{-1}-Y^{-1}=X^{-1}(Y-X)Y^{-1}$ applied to
$X=\hat\Sigma_\beta'$ and $Y=B\hat\Sigma_\beta B^\top$, with
$u=B(\theta-\mu_c)$ the residual in transformed standardized coordinates,
together with
\begin{equation*}
|u^\top(X^{-1}-Y^{-1})u|\le\|X^{-1}\|\,\|Y^{-1}\|\,\|X-Y\|\,\|u\|^2 ;
\end{equation*}
the minimum moves by at most the largest per-centroid change,
$|\min_c q'_c-\min_c q_c|\le\max_c|q'_c-q_c|$. This bound assumes a common fixed shrinkage intensity in both standardized coordinate systems.
\end{proof}

\subsection{Proposition A.7 (What Healthy Data Identifies)}

\begin{proposition}\label{propA:ident}
Consider the linear-Gaussian instance of Eq.~(1) of the main paper,
$\theta=\mu_0+B_Ce_c+B_Uz_u+\eta$, with observed condition $c$. Let
$r_U$ be the dimension of the unit-effect latent vector, so that
$B_U\in\mathbb{R}^{d\times r_U}$ and $z_u\sim\mathcal{N}(0,I_{r_U})$
i.i.d.\ across units. Let $\eta\sim\mathcal{N}(0,\Sigma_n)$. From the law of
healthy data over (units, conditions), the
following are identified: the centroids $\{\mu_c\}$, hence the orbit
span $V$; the total covariance
$\Sigma_{tot}=B_UB_U^\top+\Sigma_n$; hence the statistic $s$, its null
law, and, for the purely transverse model of Prop.~A.2, the
population power law $\lambda_\perp\mapsto h_d(\lambda_\perp)$. With replicate windows per unit, the within-unit and between-unit
covariances identify the pair $(B_UB_U^\top,\Sigma_n)$, hence the
per-unit blind set $\mathrm{span}(B_U)$ of Prop.~A.4(iii); from the
single-window marginal alone the pair is identified only up to the
admissible decompositions
\begin{equation*}
\{(S,\ \Sigma_{tot}-S):0\preceq S\preceq\Sigma_{tot},\
\mathrm{rank}\,S\le r_U\}.
\end{equation*}
A new unit's realized offset $B_Uz_u$ is
identified by no healthy data, which Prop.~A.8 prices.
\end{proposition}

\begin{proof}
Conditionally on $c$, the single-window marginal of healthy $\theta$
over a random unit is $\mathcal{N}(\mu_c,\Sigma_{tot})$, determined by
its first two moments, which proves the positive part and the
single-window non-identifiability: for admissible $S\neq B_UB_U^\top$
with $\tilde B_U\tilde B_U^\top=S$, $\tilde\Sigma_n=\Sigma_{tot}-S$, the
single-window marginal is unchanged while
$\mathrm{span}(\tilde B_U)\neq\mathrm{span}(B_U)$ in general. With
$n\ge2$ windows per unit, however, the within-unit covariance
identifies $\Sigma_n$ and the between-unit covariance of unit means
identifies $B_UB_U^\top$, so the decomposition is recovered. Finally
$z_u$ is drawn afresh for an unseen unit, so no healthy data determines
its realization.
\end{proof}

\begin{remark}\label{remA:ident}
The proposition separates two notions the informal literature
conflates. \emph{Ensemble} detectability (the AUROC a given displacement
achieves against the population of new units) depends on the displacement
and $(\Sigma_{tot},\{\mu_c\})$ only, the latter fully learnable from
healthy data. A \emph{specific new
unit}'s guarantee depends on its realized offset $B_Uz_u$, which no
healthy data supplies; it requires per-unit calibration data, and even
the ensemble-level threshold is priced by Prop.~A.8 at $\sqrt{\alpha/k}$
in the number of units.
The detection experiments accordingly target the population level;
XJTU-SY supplies the per-unit reference through each bearing's own
run-in.
\end{remark}

\subsection{Proposition A.8 (Units Are the Currency of Calibration)}

\begin{proposition}\label{propA:units}
Fix $\alpha\in(0,\tfrac14]$ and $d\ge1$. Conditionally on a unit
severity $\lambda$, healthy window scores are i.i.d.\ with
$S^2\sim\chi'^2_d(\lambda)$; severities are i.i.d.\ $\lambda_u\sim G$
across units. A calibration procedure observes $k$ units with
$n\in\mathbb{N}\cup\{\infty\}$ windows each and outputs a threshold
$\hat\tau$, whose population-averaged false-positive rate over a
randomly drawn new unit is
\begin{equation*}
R_G(\hat\tau)=\mathbb{E}_{\lambda\sim G}\,
P\big(\chi'^2_d(\lambda)>\hat\tau^2\big).
\end{equation*}
Then:
\emph{(i)} there is a universal $c>0$ (one may take $c=1/182$) such
that for every $n$, including $n=\infty$, and every $k\ge1/(8\alpha)$,
\begin{equation*}
\inf_{\hat\tau}\ \sup_{G}\ \mathbb{E}_G\big|R_G(\hat\tau)-\alpha\big|
\;\ge\; c\,\sqrt{\alpha/k},
\end{equation*}
the supremum running over two-point severity laws;
\pt{(ii)} with $n=\infty$, the empirical mixture quantile $\hat\tau$
solving $\tfrac1k\sum_{u}\bar F_{\lambda_u}(\hat\tau)=\alpha$ satisfies
$|R_G(\hat\tau)-\alpha|\le\sqrt{\ln(2/\delta)/(2k)}$ with probability
at least $1-\delta$, for every $G$.
\end{proposition}

\begin{proof}
\emph{(i) Reduction.} Conditionally on $(\lambda_1,\dots,\lambda_k)$,
the windows are drawn from a kernel that does not depend on $G$; an
observer who sees the severities directly can simulate any finite-$n$
dataset, so every finite-$n$ procedure is a randomized procedure in
the revealed-severity experiment, and it suffices to bound that
experiment (the two-point bound below holds for randomized rules).

\emph{Construction.} Write $\bar F_\lambda(\tau)
=P(\chi'^2_d(\lambda)>\tau^2)$ and set
$\varepsilon=\sqrt{\alpha/(32k)}$, which is $\le\alpha/2$ for
$k\ge1/(8\alpha)$. Choose $\tau_1$ with
$\bar F_0(\tau_1)\le\varepsilon/8$, then $\lambda_1$ with
$\bar F_{\lambda_1}(\tau_1)\ge1-\varepsilon/8$ (possible since
$\bar F_\lambda(\tau_1)\to1$ as $\lambda\to\infty$), and let
\begin{equation*}
G_\pm=(1-p_\pm)\delta_0+p_\pm\delta_{\lambda_1},\qquad
p_\pm=\alpha\pm\varepsilon.
\end{equation*}
By stochastic monotonicity,
$\tau\ge\tau_1$ implies $\bar F_0(\tau)\le\varepsilon/8$, and
$\tau<\tau_1$ implies $\bar F_{\lambda_1}(\tau)\ge1-\varepsilon/8$.

\emph{Every threshold fails on one hypothesis.} Write
\begin{equation*}
R_\pm(\tau)=(1-p_\pm)\bar F_0(\tau)+p_\pm\bar F_{\lambda_1}(\tau);
\end{equation*}
we claim $\max_\pm|R_\pm(\tau)-\alpha|\ge\varepsilon/8$ for every
$\tau$. If $\tau\ge\tau_1$, put $\varphi=\bar F_{\lambda_1}(\tau)
-\bar F_0(\tau)$: for $\varphi\ge1/8$,
\begin{equation*}
\max_\pm|R_\pm-\alpha|\ge\tfrac12|R_+-R_-|=\varepsilon\varphi
\ge\varepsilon/8,
\end{equation*}
while for $\varphi<1/8$,
$R_\pm\le\varepsilon/8+(\alpha+\varepsilon)/8\le\alpha/4$, so
$|R_\pm-\alpha|\ge3\alpha/4\ge\varepsilon$. If $\tau<\tau_1$, put
$\psi=\bar F_0(\tau)$: for $\psi\le\varepsilon/4$,
$R_-\le p_-+\varepsilon/4=\alpha-3\varepsilon/4$, while for
$\psi>\varepsilon/4$,
\begin{equation*}
R_+\ge p_++(1-p_+)\varepsilon/4-p_+\varepsilon/8\ge\alpha+\varepsilon
\end{equation*}
(using $1-p_+\ge5/8$, $p_+\le3/8$).

\emph{Indistinguishability.} The revealed data are $k$ i.i.d.\ draws
differing only in the atom weight, so
\begin{align*}
\mathrm{KL}\big(G_+^{\otimes k}\,\|\,G_-^{\otimes k}\big)
&=k\,\mathrm{KL}\big(\mathrm{Ber}(p_+)\|\mathrm{Ber}(p_-)\big)\\
&\le \frac{4k\varepsilon^2}{p_-(1-p_-)}\\
&\le\frac{16k\varepsilon^2}{\alpha}\le\frac12 ,
\end{align*}
hence $\mathrm{TV}\le\frac12$ by Pinsker. For any (randomized)
$\hat\tau$,
\begin{align*}
\max_\pm\mathbb{E}_\pm|R_\pm(\hat\tau)-\alpha|
&\;\ge\;\frac{\varepsilon}{8}\cdot\frac{1-\mathrm{TV}}{2}\\
&\;\ge\;\frac{\varepsilon}{32}
\;=\;\frac{1}{32\sqrt{32}}\,\sqrt{\alpha/k}.
\end{align*}

\pt{(ii)} For fixed $\tau$, $\lambda\mapsto\bar F_\lambda(\tau)$ is
nondecreasing with values in $[0,1]$, so integration by parts gives
$|R_{\hat G_k}(\tau)-R_G(\tau)|\le\sup_t|\hat G_k(t)-G(t)|$, which is
at most $\sqrt{\ln(2/\delta)/(2k)}$ with probability $1-\delta$ by the
Dvoretzky--Kiefer--Wolfowitz inequality with Massart's constant
\citep{massart1990tight}. Solving $R_{\hat G_k}(\hat\tau)=\alpha$
(possible by continuity of $\bar F_\lambda$ in $\tau$) transfers the
bound to $|R_G(\hat\tau)-\alpha|$.
\end{proof}

\begin{remark}\label{rem:units}
Additional windows per unit improve estimation (they shrink the noise
inside Prop.~A.1's scope) but cannot remove the unit-level floor of
calibration error; only additional units lower it. At $k=5$ and $\alpha=0.05$ the rate
$\sqrt{\alpha/k}$ evaluates to $\approx0.1$, while the universal
constant in (i) is small ($c=1/182$): the proposition fixes the rate,
and the Monte Carlo audit (Calibration Audit section) supplies
magnitudes. The optimistic/conservative bracket of the calibration audit
and the missed alarms of the run-to-failure study are consistent with
this unit-level granularity, though the bound alone does not predict
their size. The remedy is
not more data from the same units but per-unit conditioning
(Remark~\ref{remA:ident}), which run-to-failure monitoring provides as the new
unit's own run-in.
\end{remark}

\section{Calibration Audit}

The main text's statements about the Gaussian idealization come from a
per-unit audit of the dynamics chart under leave-one-healthy-unit-out
(Table~\ref{tab:calaudit}). For each held-out unit we compare the
observed AUROC with two predictions. The $\chi^2$ prediction is the
noncentral-$\chi^2$ AUROC of Prop.~\ref{propA:detect}, with the effective
degrees of freedom moment-fitted to the training healthy norms and the
noncentralities taken from the damaged norms. The nested empirical
prediction scores the held-out damage against the healthy scores of
training units, each scored by a geometry fit without it. The
first is optimistic by $+0.027$ on average, the second conservative by
$-0.069$, and the two bracket the observed AUROC for five of six units.
The exception, K002, is the unit whose residual norm-square is far more
dispersed than $\chi^2$ (var/mean $4.7$ against $2$).

\begin{table}[t]
\centering
\small
\setlength{\tabcolsep}{4pt}
\begin{tabular}{@{}lccccc@{}}
\toprule
unit & observed & $\chi^2$ pred. & empirical pred. & var/mean & FPR \\
\midrule
K001 & $0.996$ & $0.997$ & $0.947$ & $1.80$ & $0.16$ \\
K002 & $0.911$ & $0.998$ & $0.946$ & $4.67$ & $1.00$ \\
K003 & $0.996$ & $0.996$ & $0.892$ & $1.58$ & $0.22$ \\
K004 & $0.980$ & $0.993$ & $0.813$ & $3.22$ & $0.47$ \\
K005 & $0.947$ & $0.997$ & $0.868$ & $8.27$ & $0.89$ \\
K006 & $0.984$ & $0.994$ & $0.935$ & $3.16$ & $0.51$ \\
\midrule
mean & $0.969$ & $0.996$ & $0.900$ & $3.78$ & $0.54$ \\
\bottomrule
\end{tabular}
\caption{Calibration audit of the dynamics chart, by held-out healthy
unit. ``var/mean'' is that of the held-out unit's residual norm-square
($2$ under $\chi^2$); FPR is realized at the nominal-$5\%$ $\chi^2$
threshold, with scale and degrees of freedom moment-fitted in-sample.}
\label{tab:calaudit}
\end{table}

The nominal $\chi^2$ threshold is unusable: it realizes FPR $0.54$ on
average and $1.00$ on K002. A scaled-$F$ null fitted in-sample does no
better ($0.53$), because the geometry is fit on the very units whose
offsets it should discount. Refitting the geometry with each training
unit left out, as the conformal section does, is what exposes the
between-unit tail.

\paragraph{Monte Carlo audit of Prop.~\ref{propA:units}.} We simulate
the proposition's setting at chart scale ($d=45$, $\alpha=0.05$):
per-unit severities are lognormal (median $e^{1.5}\approx4.5$, log-sd
$1$, heavier-tailed than the proposition's two-point laws), each unit
contributes $n$ windows with $S^2\sim\chi'^2_d(\lambda_u)$, and the
threshold is the pooled empirical $(1-\alpha)$ quantile over $k$ units
and $n$ windows, the idealized form of the nested calibration. The
error is $\mathbb{E}|R_G(\hat\tau)-\alpha|$ over $2{,}000$ replicates.
With $n=400$ the error falls from $0.046$ at $k=3$ to $0.039$, $0.030$,
$0.023$, $0.016$, and $0.011$ at $k=5,10,20,40,80$. The fitted log--log
slope is $-0.425$, inside the pre-registered band $[-0.65,-0.35]$, and
the last two doublings give $-0.51$. With $k=5$ the error is flat in the
number of windows: $0.045$, $0.040$, $0.039$, $0.039$ for
$n=25,100,400,1{,}600$ (max/min $1.15$). At $k=5$, $n=400$ it is within
a factor of three of $\sqrt{\alpha(1-\alpha)/k}=0.098$, as also
pre-registered.

\section{Conformal Calibration and the $\alpha$-Sweep}

The deployable threshold is obtained by conformal prediction, and the
exchangeable unit is the physical unit, not the window. Three
thresholds are compared on the augmented chart under
leave-one-healthy-unit-out, with means over the 6 rotations. The
\emph{pooled} threshold takes the $(1-\alpha)$ empirical quantile of
all training-unit healthy window scores; this is window-level
conformal, which treats windows as exchangeable with a new unit. The
\emph{nested} threshold refits
the geometry leaving out each training unit, scores that unit's
held-out healthy windows, and takes the $(1-\alpha)$ quantile of the
pooled out-of-unit scores; this is unit-level cross conformal, as a
construction a cross-fitted CDF-pooling rule, with the geometry
refit per left-out unit. The \emph{unit-max} threshold
takes the maximum of the per-unit $(1-\alpha)$ quantiles. If the $k$ calibration-unit quantiles and the new-unit quantile are
exchangeable, the new-unit quantile exceeds the calibration maximum with
probability at most $1/(k+1)$. This gives rank coverage of at least $5/6$
when $k=5$ under that premise. We do not establish this exchangeability
for the refitted scores used in the experiment. In each rotation, FPR is
measured on the held-out healthy bearing and TPR on all fault windows.
Table~\ref{tab:conformal} reports the means over rotations.

\begin{figure}[t]
\centering
\includegraphics[width=0.95\columnwidth]{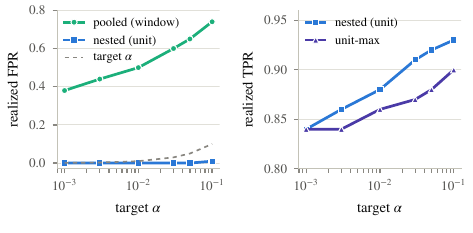}
\caption{The conformal $\alpha$-sweep of Table~\ref{tab:conformal}.
Left: pooled window-level calibration realizes a false-positive rate an
order of magnitude above every target, while unit-level calibration
stays at or below it (unit-max, identically $0$, is omitted). Right:
the true-positive cost of the two unit-level variants.}
\label{figA:conformal}
\end{figure}

Treating the group rather than the observation as the exchangeable
object is established in the conformal literature: distribution-free
prediction sets exist for two-layer hierarchical models (units drawn
i.i.d., windows exchangeable within a unit), which is the regime of
Prop.~A.8 \citep{dunn2023distribution}, and the coverage gap is bounded
when exchangeability fails outright \citep{barber2023conformal}. Our
nested procedure follows the two-layer prescription, with a
per-unit geometry refit (cross conformal rather than a single split).
Prop.~A.8 contributes the complementary direction: a minimax lower
bound showing that no calibration procedure, conformal or otherwise,
improves on the $\sqrt{\alpha/k}$ unit budget, however many windows
each unit supplies. Figure~\ref{figA:conformal} plots the sweep of
Table~\ref{tab:conformal}.

The rotation means conceal no weak unit. Re-running the nested protocol
with per-unit recording (a pre-registered follow-up) shows every
evaluation unit at zero realized false positives for every
$\alpha\le0.05$; at $\alpha=0.1$ the six units realize $0.069$, $0.003$,
and four zeros against the nominal $0.1$. The pooled true-positive rate
decomposes into per-bearing rates with median $1.00$ at $\alpha=0.05$:
nine of the eleven real-damage bearings sit at $0.998$ or above, and the
two weakest are KI04 at $0.55$ and KA30 at $0.58$. The distributional
view leaves the operating point unchanged and names its weakest members.

\begin{table}[t]
\centering
\small
\setlength{\tabcolsep}{4pt}
\begin{tabular}{@{}lcccccc@{}}
\toprule
target $\alpha$ & 0.001 & 0.003 & 0.01 & 0.03 & 0.05 & 0.1 \\
\midrule
\multicolumn{7}{@{}l}{\emph{realized FPR}} \\
pooled (window) & 0.38 & 0.44 & 0.50 & 0.60 & 0.65 & 0.74 \\
nested (unit) & 0.00 & 0.00 & 0.00 & 0.00 & 0.00 & 0.01 \\
unit-max & 0.00 & 0.00 & 0.00 & 0.00 & 0.00 & 0.00 \\
\midrule
\multicolumn{7}{@{}l}{\emph{realized TPR}} \\
nested (unit) & 0.84 & 0.86 & 0.88 & 0.91 & 0.92 & 0.93 \\
unit-max & 0.84 & 0.84 & 0.86 & 0.87 & 0.88 & 0.90 \\
\bottomrule
\end{tabular}
\caption{Conformal calibration $\alpha$-sweep (augmented chart).
Window-level (pooled) conformal under-covers severely, with realized FPR
an order of magnitude above target, because windows of a new unit are
not exchangeable with training windows under the offset $\delta_u$.
Unit-level (nested) conformal removes that optimism and keeps high
TPR, but at $k=5$ units the realized FPR is pinned near $0$ and the
grid cannot resolve a target $\alpha$ below the unit granularity:
Prop.~A.8's $\sqrt{\alpha/k}$ floor prices this granularity in rate,
though not in magnitude. The
dynamics chart gives the same FPR pattern at far lower TPR ($0.58$ at
$\alpha=0.05$ vs.\ $0.92$ here). The operating point quoted in
the main text (FPR $0.000$/TPR $0.921$) is the nested row at
$\alpha=0.05$.}
\label{tab:conformal}
\end{table}

\section{A Monte Carlo Sweep of the Detectability Law}

\begin{figure}[t]
\centering
\includegraphics[width=0.92\columnwidth]{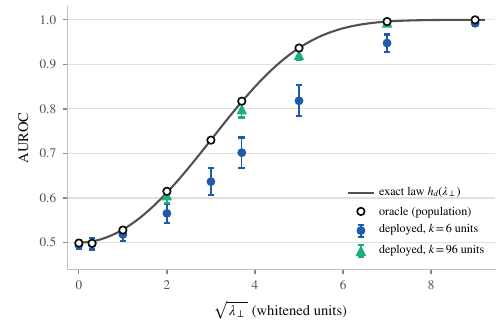}
\caption{Monte Carlo sweep of the detectability law at chart scale
($d=45$, $r=3$ orbit, purely transverse displacements, ensemble draws).
The oracle statistic (true geometry, condition known) sits on the exact
law $h_d$ to $0.004$. The deployed minimum with geometry estimated from
$k=6$ units runs conservative by up to $0.12$ at mid-sweep and recovers
the law as the unit budget grows ($k=96$: maximum deviation $0.018$).
Error bars are $\pm1$ sd over $20$ replicates.}
\label{figA:lambda-sweep}
\end{figure}

The audits above bracket the law's deployment error on real data; a
synthetic sweep isolates the law itself. We draw from the paper's
linear-Gaussian model at chart scale ($d=45$, four conditions spanning
an $r=3$ orbit), construct fault displacements purely transverse to the
whitened orbit with $\|Wd_f\|^2=\lambda_\perp$ exact, and sweep
$\sqrt{\lambda_\perp}$ from $0$ to $9$; the grid includes the $0.3$ and
$3.7$ anchors of the synthetic table. Test windows are ensemble draws,
so the sweep addresses the population law, while per-unit tails remain
the calibration audit's subject. Three statistics run on each grid
point over $20$ replicates: the oracle residual with true geometry and
known condition, the projection quotient with estimated geometry, and
the deployed minimum of the main paper's Algorithm~1.

Of the four pre-registered predictions, two were confirmed and two
missed (Fig.~\ref{figA:lambda-sweep}). The oracle arm matches the exact
noncentral law with maximum deviation $0.004$, and the closed-form
approximation $\Phi\big(\lambda/(2\sqrt{d+\lambda})\big)$ agrees with
the exact law to $0.004$ at this $d$. The two estimated arms missed
their pre-registered bounds of $0.05$ and $0.03$: with a Paderborn-like
budget of $k=6$ healthy units, both run conservative by up to $0.12$ at
mid-sweep. The minimum and the projection track each other within
$0.01$ everywhere, so the choice between the two deployed statistics is
immaterial next to the estimation error. A follow-up control, also
pre-registered, attributes that error: sweeping the unit budget with
everything else fixed shrinks the maximum deviation from $0.131$ at
$k=6$ to $0.079$ at $24$ and $0.018$ at $96$. The exact law applies to the oracle
statistic. In this simulation, the fitted score approaches the oracle AUROC
curve as the number of training units increases. On the benchmarks, the
alarm threshold for the fitted score is set empirically.

\section{Noise Stress Test}

\begin{figure}[t]
\centering
\includegraphics[width=0.95\columnwidth]{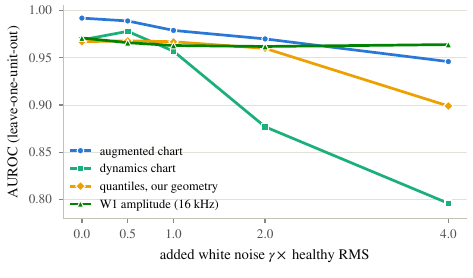}
\caption{Additive-noise stress (the numbers of Table~\ref{tab:noise}).
The ranking inverts as noise grows: amplitude statistics are the most
robust family, and the dynamics chart degrades fastest.}
\label{figA:noise}
\end{figure}

White noise at $\gamma\times$ the per-condition healthy RMS is added to
every window (training and evaluation) and the full pipeline is re-run
per level. Leave-one-unit-out AUROC is reported in
Table~\ref{tab:noise} and plotted in Figure~\ref{figA:noise}.

\begin{table}[t]
\centering
\small
\setlength{\tabcolsep}{4.5pt}
\begin{tabular}{@{}lccccc@{}}
\toprule
$\gamma$ & 0 & 0.5 & 1 & 2 & 4 \\
\midrule
dynamics chart & 0.969 & 0.978 & 0.957 & 0.877 & 0.796 \\
quantiles, our geom. & 0.967 & 0.968 & 0.967 & 0.960 & 0.899 \\
augmented chart & 0.992 & 0.989 & 0.979 & 0.970 & 0.946 \\
W1 amplitude, 16\,kHz & 0.971 & 0.966 & 0.963 & 0.962 & 0.964 \\
\bottomrule
\end{tabular}
\caption{Additive-noise stress. Amplitude statistics are the most
robust family because the noise acts directly on the amplitude
distribution of both reference and test windows; added noise flattens
the AR pole structure and lowers the envelope-band signal-to-noise
ratio, so the dynamics chart degrades fastest. The law of Prop.~A.2
rank-orders the observed degradation of our method across all five
levels, with optimism $+0.02$--$0.07$. At $\gamma=4$ the whitened
geometry on quantile features ($0.899$) falls below the plain $L_1$
quantile distance ($0.964$): when the noise dominates, the fault
displacement aligns with the largest nuisance directions and whitening
down-weights the directions that remain informative.}
\label{tab:noise}
\end{table}

\section{Sample Efficiency}

\begin{figure}[t]
\centering
\includegraphics[width=0.95\columnwidth]{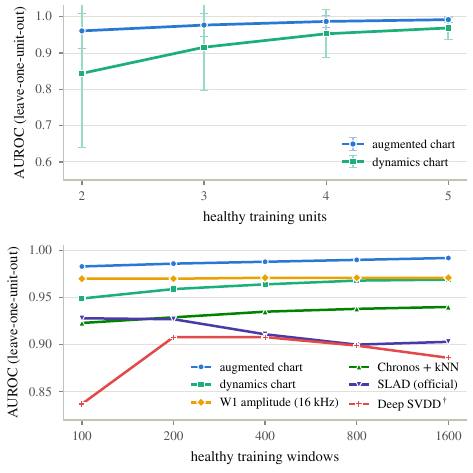}
\caption{Sample efficiency. Top: leave-one-unit-out AUROC against the
number of healthy training units (mean $\pm$ sd over rotations).
Bottom: AUROC against healthy training windows per fold.}
\label{figA:efficiency}
\end{figure}

Figure~\ref{figA:efficiency} traces detection against the healthy data
budget, with numbers from the shipped experiment records. Two healthy
training units leave the dynamics chart unstable across rotations (sd
$0.205$); each added unit tightens it, since every part of the geometry
is estimated across units. Against training windows the closed-form
charts sit near their asymptote at 100 windows per fold ($0.983$
augmented, $0.949$ dynamics), while the learned baselines gain little
or degrade.

\section{Window Length}

The $0.256$\,s window ($16{,}384$ samples, about six shaft revolutions at
1500\,rpm) was never tuned. We sweep it under the identical Paderborn
protocol, holding the number of windows fixed (8 per record, 10 records
per unit--condition cell, so the longest windows overlap) and changing
only their length (Table~\ref{tab:window}). The $0.256$\,s arm
reproduces the main-text values exactly. Detection degrades gracefully
on the short side and saturates on the long side: the dynamics chart
gains $0.006$ from quadrupling the window beyond $0.256$\,s. The
within-unit share of healthy variance, the trace of the
within-(unit, condition) covariance over that of the within-condition,
across-unit covariance, falls from $0.64$ to $0.24$ over the sweep.
Longer windows thus shrink the estimation noise $\Sigma_n$ while the
unit scatter $\Sigma_U$ remains, which is the saturation
Props.~\ref{propA:whiten} and~\ref{propA:units} anticipate: past the
point where unit scatter dominates, more data per unit does not help.
All six predictions registered before the run were confirmed.

\begin{table}[t]
\centering
\small
\begin{tabular}{@{}lccc@{}}
\toprule
window & dynamics & augmented & within-unit \\
 & chart & chart & share \\
\midrule
$0.064$\,s & $0.941\pm0.044$ & $0.975\pm0.007$ & $0.64$ \\
$0.128$\,s & $0.957\pm0.043$ & $0.983\pm0.008$ & $0.55$ \\
$0.256$\,s & $0.969\pm0.031$ & $0.992\pm0.007$ & $0.44$ \\
$0.512$\,s & $0.974\pm0.024$ & $0.996\pm0.004$ & $0.34$ \\
$1.024$\,s & $0.975\pm0.024$ & $0.997\pm0.004$ & $0.24$ \\
\bottomrule
\end{tabular}
\caption{Window-length sweep on Paderborn (leave-one-healthy-unit-out
AUROC, mean $\pm$ sd over 6 rotations; window count held fixed). The
last column is the within-unit share of healthy variance in
standardized chart coordinates.}
\label{tab:window}
\end{table}

\section{Joint Unit-by-Condition Hold-Out}

Paderborn's six healthy units and four conditions allow holding out a
unit and a condition at once. For each of the $24$ (unit $h$, condition
$g$) pairs, the evaluation set is unit $h$'s healthy windows at $g$
against every damaged bearing at $g$, and it is scored under three
training sets: all healthy units but $h$ (unit held out, every condition
seen), all healthy data at conditions other than $g$ (condition held
out, unit $h$ seen elsewhere), and healthy data with both held out. The
pipelines and cached features are those of the main text, with nothing
re-tuned. Three conditions run at 1500\,rpm and differ in load torque or
radial force; the fourth is the only 900\,rpm condition.

Distances to the seen orbit, in whitened units of the geometry fit
without $g$, explain the split. The held-out healthy centroids of the
three 1500\,rpm conditions sit $1.34$, $1.40$, and $5.06$ off the span of
the remaining centroids; the 900\,rpm centroid sits $14.0$ off it, while
damaged-bearing centroids lie $17$--$24$ from the held-out healthy
centroid. The 1500\,rpm hold-outs are therefore interpolations near the
seen orbit, and the 900\,rpm hold-out is an extrapolation almost as far
from the orbit as the faults.

\begin{table}[t]
\centering
\small
\setlength{\tabcolsep}{3.5pt}
\begin{tabular}{@{}lcccccc@{}}
\toprule
& \multicolumn{2}{c}{unit out} & \multicolumn{2}{c}{condition out} &
\multicolumn{2}{c}{both out} \\
arm & 1500 & 900 & 1500 & 900 & 1500 & 900 \\
\midrule
dynamics, nn & $0.983$ & $0.966$ & $0.994$ & $0.749$ & $0.974$ & $0.656$ \\
dynamics, quotient & $0.973$ & $0.953$ & $0.991$ & $0.732$ & $0.968$ & $0.648$ \\
augmented, nn & $1.000$ & $0.991$ & $1.000$ & $0.818$ & $1.000$ & $0.814$ \\
amplitude, nn & $1.000$ & $0.918$ & $1.000$ & $0.837$ & $1.000$ & $0.836$ \\
amplitude, global & $1.000$ & $0.855$ & $1.000$ & $0.856$ & $1.000$ & $0.855$ \\
\bottomrule
\end{tabular}
\caption{Joint unit-by-condition hold-out on Paderborn (AUROC averaged
over held-out units; ``1500'' averages the three 1500\,rpm conditions,
``900'' is the single 900\,rpm condition). ``nn'' is the deployed
minimum-distance score, ``quotient'' projects out the seen orbit span,
and ``amplitude'' uses the 64 quantile features in the same geometry
(nn) or by distance to the global healthy mean.}
\label{tab:joint}
\end{table}

Table~\ref{tab:joint} shows the map's prediction on both sides. Near the
orbit, holding out the condition on top of the unit costs the dynamics
chart little ($0.983\to0.974$). Far from it, the same chart falls from
$0.966$ to $0.656$ once the 900\,rpm condition is unseen: the
approximate impossibility of Remark~\ref{rem:approx}, where a condition
change reproduces most of a fault's displacement. Amplitude quantiles saturate
near the orbit and degrade less far from it, so the dynamics chart is
not the stronger representation in this protocol; the experiment tests
where the theory says detection should hold, not which chart wins. All
five registered predictions held. The scores are within-condition
rankings, not calibrated thresholds: a deployed threshold at an unseen
condition would need the per-condition or per-unit calibration of the
main text.

\section{XJTU-SY Sensitivity Audit}

Under the deployed rule, self-calibrated amplitude quantiles tie the
chart (chart ahead on 6 of 15 bearings) with complementary onsets; on the
one mixed-mode bearing the chart alarms $1{,}826$\,min earlier.
All choices of the run-to-failure protocol were pre-registered; this
section sweeps them. Throughout, a false alarm is an alarm inside the
assumed-healthy run-in: fault onset is not annotated, so lead time is
measured to end of life. \emph{Threshold grid} ($k_\sigma\in\{4..8\}\times$
persistence $\in\{1,2,3,5\}$, default run-in): all 20 combinations keep
alarms at 14--15 of 15; false alarms are 0 at the deployed $(6,3)$ and
reach 3/15 only at the loosest corner $(4,1)$. At persistence 3 the
median lead fraction is stable across $k_\sigma\in\{4..7\}$
($0.727/0.720/0.708/0.689$) and collapses at $k_\sigma{=}8$ ($0.431$).
\emph{Run-in length} (short $=\min(10,n/8)$, default $=\min(20,n/4)$,
long $=\min(40,n/3)$ files, at $(6,3)$): alarms 15/14/15 of 15, false
alarms 0 throughout; median lead fraction $0.865/0.708/0.582$. The
margin shrinks monotonically as early life is absorbed into the
baseline. Detection capability is therefore insensitive across the
grid, while the advance-warning magnitude depends on the setting and
should be reported together with it; we report the pre-registered
default.
\emph{Typing window}: 11/11 single-mode accuracy holds for every
late-life window in $\{50,30,20,10\}\%$ of life.

\section{Same-Chart Design-Space Matrix}

Classical detectors evaluated on the identical augmented chart and LOO
protocol (mean $\pm$ sd over 6 rotations; ``$c$ granted'' = true
condition label supplied at test time; our mechanisms never use it).

\begin{table}[t]
\centering
\small
\begin{tabular}{@{}lcc@{}}
\toprule
Detector & AUROC & op.\ (FPR/TPR) \\
\midrule
per-cond metric, nn (no label) & $0.997\pm0.003$ & $0.011/0.908$ \\
per-cond Mahal.\ ($c$ granted) & $0.995\pm0.006$ & \\
\textbf{ours: pooled metric $+$ nn} & $0.992\pm0.007$ & $0.000/0.921$ \\
cond.\ regr.\ $+T^2$ ($c$ granted) & $0.992\pm0.007$ & \\
PCA--SPE, per-cond ($c$ gr.) & $0.990\pm0.010$ & \\
global Mahalanobis & $0.982\pm0.010$ & \\
PCA--SPE, global & $0.977\pm0.013$ & \\
diagonal metric $+$ nn & $0.971\pm0.015$ & \\
\midrule
\multicolumn{3}{@{}l}{\emph{same matrix on the dynamics-only chart}} \\
per-cond metric, nn (no label) & $0.977\pm0.023$ & \\
per-cond Mahal.\ ($c$ granted) & $0.970\pm0.035$ & \\
ours: pooled metric $+$ nn & $0.969\pm0.031$ & \\
cond.\ regr.\ $+T^2$ ($c$ granted) & $0.969\pm0.030$ & \\
global Mahalanobis & $0.960\pm0.034$ & \\
PCA--SPE, global & $0.944\pm0.040$ & \\
PCA--SPE, per-cond ($c$ gr.) & $0.941\pm0.056$ & \\
diagonal metric $+$ nn & $0.940\pm0.021$ & \\
\bottomrule
\end{tabular}
\caption{Design-space audit: each classical same-chart detector is a
corner of the design space (centering $\times$ covariance scope
$\times$ pooling $\times$ assignment). Condition regression$+T^2$ with
the correct scope, the SHM data-normalization recipe, coincides with
our measured-condition variant. The per-condition-metric nearest
centroid attains the best AUROC but a worse nested operating point than
the pooled version; deployment follows the operating point. Operating
points use the nested unit-level threshold at $\alpha=0.05$.}
\label{tab:matrix}
\end{table}

\section{Selective Typing and Abstention}

Table~\ref{tab:typingA} gives the Paderborn bearing-level typing of the
main text. Averaging the order spectra over a bearing's full records
lifts the short-window result from 8/11 to 10/11; both gains are
inner-race bearings near a zero margin, lifted by the $\sqrt{M}$
averaging gain of Prop.~\ref{propA:anchor}(ii).

\begin{table}[t]
\centering
\small
\begin{tabular}{@{}lcc@{}}
\toprule
& short windows & full records \\
\midrule
per-bearing accuracy & 8/11 & \textbf{10/11} \\
\quad outer race & 5/5 & 5/5 \\
\quad inner race & 3/6 & 5/6 \\
\bottomrule
\end{tabular}
\caption{Physics-anchored typing of Paderborn real damage (Alg.~2 of the
main paper). Inputs beyond vibration: bearing geometry and measured
speed; no fault labels.}
\label{tab:typingA}
\end{table}

The anchor margin $m=\log_{10}(E_I/E_O)$ (or, for the three-class CWRU
case, $\log_{10}$ of the ratio of the top two anchor energies) serves as
an abstention score: typing abstains when $|m|$ is below a
threshold. Pooling the single-mode bearings of Paderborn (11) and
XJTU-SY (11 OR/IR) gives 22 cases at raw accuracy
$0.955$ (one error, KI16). Ranking by $|m|$, the lowest-confidence
cases are the un-anchored XJTU cage bearing ($|m|=0.01$), the single
Paderborn error (KI16, $|m|=0.05$), and a correct low-margin
outer-race bearing (KA15, $|m|=0.12$). The cage lies outside the
22-case pool; within the pool KI16 is least confident, and abstaining
on it yields $100\%$ selective accuracy at $95.5\%$
coverage. This is read off the ranking after the fact; no abstention
threshold was fixed in advance. Out-of-taxonomy faults have lower confidence than single-mode
faults (median $|m|$ $0.88$ vs.\ $0.96$), and the CWRU ball records
that the benchmark documents as lacking classical signatures have lower
margins than the outer/inner-race records (mean $0.42$ vs.\ $0.78$). We
do not claim reliable cage rejection: of the two XJTU cage bearings one
abstains ($|m|=0.01$) while the other is confidently labelled
outer-race ($|m|=1.33$), and with two cage bearings we report the
margin distribution rather than a rejection rate.
Table~\ref{tab:contract} lists the information each task needs at
deployment; the condition label there is a training label for healthy
data, not a test-time input to the detector.

\begin{table}[t]
\centering
\small
\setlength{\tabcolsep}{4pt}
\begin{tabular}{@{}lcccc@{}}
\toprule
Setting & healthy & cond. & geom./ & damaged \\
 & data & label & speed & data \\
\midrule
detector $+$ null threshold & yes & yes & --- & no \\
candidate-fault feasibility & yes & yes & model & no \\
post-hoc feasibility audit & yes & yes & --- & yes \\
physics-anchored typing & --- & --- & yes & no \\
\bottomrule
\end{tabular}
\caption{Deployment-time information contract. Healthy data with
condition labels suffices to build the detector and its null threshold
and to compute feasibility for a \emph{candidate} fault mechanism; the
transverse displacement and class-direction angles of an \emph{unknown}
fault are not identifiable from healthy data and are audited post hoc
on damaged records. Typing requires bearing geometry and a measured
speed; it returns an anchor-set label with a confidence margin and
supports abstention by that margin, but reliable rejection of
out-of-anchor faults is empirical, not guaranteed.}
\label{tab:contract}
\end{table}

\section{Full Detection Baseline Table}

\begin{table}[t]
\centering
\small
\begin{tabular}{@{}lc@{}}
\toprule
Method & LOO AUROC \\
\midrule
\textbf{Ours: augmented chart $+$ metric $+$ orbit} & $\mathbf{0.992\pm0.007}$ \\
Ours: dynamics chart only & $0.969\pm0.031$ \\
Ours: amplitude block only, same geometry & $0.967\pm0.012$ \\
Ours: augmented, Tyler scatter & $0.986\pm0.007$ \\
\midrule
\multicolumn{2}{@{}l}{\emph{Classical (healthy-only)}} \\
W1 amplitude, per-cond, 16\,kHz & $0.971\pm0.009$ \\
W1 amplitude, per-cond, 64\,kHz & $0.957\pm0.032$ \\
Naive model space & $0.934\pm0.018$ \\
Signal-band kNN, global & $0.884\pm0.173$ \\
W1 spectrum, per-cond & $0.879\pm0.058$ \\
OC-SVM (signal bands) & $0.829\pm0.078$ \\
Isolation Forest (signal bands) & $0.780\pm0.267$ \\
Stat-Mahalanobis, per-cond & $0.666\pm0.161$ \\
\midrule
\multicolumn{2}{@{}l}{\emph{Foundation models (official packages,
2024--25)}} \\
Chronos-T5 $+$ kNN, per-cond & $0.940\pm0.044$ \\
Chronos-T5 $+$ kNN, global & $0.938\pm0.039$ \\
TTM embedding $+$ kNN, per-cond & $0.548\pm0.146$ \\
TTM forecast residual, per-cond & $0.496\pm0.007$ \\
MOMENT-1-small embed.\ $+$ kNN & $0.705\pm0.043$ \\
MOMENT-1-base embed.\ $+$ kNN & $0.685\pm0.062$ \\
MOMENT-1-large embed.\ $+$ kNN & $0.715\pm0.096$ \\
MOMENT-1-large reconstruction & $0.387\pm0.123$ \\
\midrule
\multicolumn{2}{@{}l}{\emph{Official implementations (DeepOD defaults,
log spectra)}} \\
SLAD & $0.903\pm0.122$ \\
GOAD & $0.869\pm0.117$ \\
NeuTraL & $0.770\pm0.132$ \\
ICL & $0.767\pm0.294$ \\
Deep Isolation Forest & $0.728\pm0.183$ \\
Deep SVDD & $0.695\pm0.162$ \\
\midrule
\multicolumn{2}{@{}l}{\emph{Learned condition-invariant (domain-adversarial)}} \\
Plain AE, spectrum & $0.964\pm0.034$ \\
DANN on condition ($\lambda{=}1$) & $0.962\pm0.032$ \\
\midrule
\multicolumn{2}{@{}l}{\emph{Our re-implementations
($^\dagger$\,oracle-tuned, augmented)}} \\
Deep SVDD, per-cond$^\dagger$ & $0.901\pm0.089$ \\
Deep SVDD, raw$^\dagger$ & $0.878\pm0.100$ \\
USAD (conv variant) & $0.805\pm0.147$ \\
Deep SVDD, envelope input$^\dagger$ & $0.787\pm0.062$ \\
Conv.\ autoencoder & $0.701\pm0.140$ \\
Deep Isolation Forest (our adaptation) & $0.679\pm0.147$ \\
\bottomrule
\end{tabular}
\caption{Complete detection baseline table (LOO over 6 healthy-unit
rotations, mean $\pm$ sd; identical protocol throughout). Official
models run at package-default settings on 256-band log spectra;
per-cond variants receive the window's condition label, the same
information our centroids use. The foundation-model reconstruction and
forecast rows are native anomaly modes on protocol-mismatched
(decimated) input, hence at or below chance; they are reported for
completeness, not as tuned detectors.}
\label{tab:detection-full}
\end{table}

\section{Feature Provenance}

The detector hyperparameters were fixed at the synthetic stage, before
any Paderborn leave-one-unit-out run: the dynamics chart (carrier AR plus
band-passed envelope AR, $d{=}45$), the Ledoit--Wolf whitening scope, and
the nearest-centroid statistic. The amplitude-quantile
block was added later, after the paired comparison showed that the
strongest classical baseline (W1 amplitude) ties the dynamics chart.
That absorption was a pre-registered test, with its predictions
recorded in the experiment header before the run, and a $64$\,kHz
variant reaches $0.991$, so the $16$\,kHz choice is not a frequency
cherry-pick. Because the block was chosen after that tie on the same
folds, we treat $0.992$ as exploratory. We report the dynamics-only result ($0.969$) next to the
augmented one ($0.992$) so the contribution does not rest on the added
block: the dynamics chart already ties the strongest classical
baseline, and the augmentation absorbs that baseline into the same
geometry rather than introducing a separately tuned feature set. The
absorption also stabilizes the rotations: the worst rotation rises from
$0.911$ to $0.979$, and the across-rotation standard deviation shrinks
from $0.031$ to $0.007$.

Two further ablations from the main text's design audit are recorded
here. Replacing the orbit-local minimum by centering on the global
healthy mean lowers the dynamics chart from $0.969$ to $0.956$. Replacing
Ledoit--Wolf whitening by Tyler's M-estimator of scatter, which makes the
pipeline exactly affine-equivariant, gives $0.986$ on the augmented
chart, below Ledoit--Wolf in all six rotations (mean $-0.006$). Tyler's
estimator guards against heavy tails within the training sample, but
the heavy tails here arise from the held-out unit's own offset
$\delta_u$, which no scatter estimate on other units can capture; this
is the calibration-side counterpart of Prop.~\ref{propA:ident}.

\section{Foundation Models}

We report the time-series foundation models reachable under our
healthy-only, leave-one-unit-out protocol, and record those we could
not run. The runnable FMs span the cost-accuracy range: a mid-size
forecasting FM (Chronos-T5, $\sim$46M parameters, $117.8$\,ms/window)
reaches $0.940$; a compact one (TTM, $\sim$1--5M, $0.4$\,ms/window) is
near chance; and MOMENT stays mediocre at every size it ships in. Each
of TTM and MOMENT is scored two ways under the identical protocol: a
per-condition kNN on the backbone embedding (the Chronos protocol) and a
native forecast or reconstruction residual, on vibration decimated
$16{\times}$ to $4$\,kHz, with no envelope and no fault labels. To
separate representation from scale we sweep MOMENT across its own
family: the flan-t5 small, base, and large backbones, $37.9$ to
$346.4$M parameters (Table~\ref{tab:moment-sweep}). Scaling the backbone
$9{\times}$ does not help: the embedding arm is flat ($0.705$, $0.685$,
$0.715$, inside its own spread), the native reconstruction arm gets
monotonically \emph{worse} ($0.638$, $0.454$, $0.387$, the largest below
chance), and per-window cost grows $16{\times}$. The conclusion holds
across families and within one: zero-shot embeddings of decimated
vibration carry little fault-discriminative structure, so the task needs
the right representation, not model scale. Nor is this an artifact of
the decimated input band. Handed the chart's own demodulated
envelope ($2$--$12$\,kHz bandpass then Hilbert, the band the envelope-AR
chart exploits), Chronos scores $0.69$ under the identical protocol,
below its $0.94$ on the raw decimated signal: a generic embedding does
not extract the fault rhythm even from the band the chart
demodulates. Newer
general-purpose TS foundation models continue to appear (e.g.,
Time-MoE \citep{shi2025timemoe} and billion-scale mixtures such as
Timer-S1 \citep{liu2026timers1}); within the tested MOMENT family and
across the families run here, added scale did not change the ranking
(Table~\ref{tab:moment-sweep}), and these remain forecasting
models in any case. The most recent task-matched methods fall outside
our healthy-only, held-out protocol rather than being overlooked
(Table~\ref{tab:fm-availability}): TimeRadar \citep{he2026timeradar}, a
2026 unsupervised anomaly foundation model, releases code but no
pretrained weights, so reproducing it requires from-scratch pretraining
on a separate corpus; ChronosAD \citep{capogrosso2026chronosad} pairs
Chronos zero-shot embeddings (already our strongest learned
baseline) with a \emph{trained} temporal head that consumes anomaly
labels; UniFault \citep{eldele2025unifault}, a bearing-specific
foundation model, is pretrained on a corpus that includes Paderborn and
XJTU-SY, so evaluating it on our testbeds is in-distribution rather than
held-out, and its downstream use is few-shot with fault labels; and
supervised domain generalization needs fault labels or known classes
\citep{wang2026integrating}. The closed-form chart remains the one method
that runs zero-shot, healthy-only, and on CPU.

\begin{table}[t]
\centering
\small
\setlength{\tabcolsep}{4pt}
\begin{tabular}{@{}lrrcc@{}}
\toprule
MOMENT & params & ms/win & embed & recon \\
\midrule
small & $37.9$M & $8.4$ & $0.705$ & $0.638$ \\
base & $113.5$M & $43.6$ & $0.685$ & $0.454$ \\
large & $346.4$M & $138.0$ & $0.715$ & $0.387$ \\
\bottomrule
\end{tabular}
\caption{MOMENT scale sweep within one model family (flan-t5
small/base/large backbones), identical healthy-only LOO protocol and
decimated-vibration input; means over 6 healthy-unit rotations.
``embed'' is per-condition kNN on the backbone embedding (the Chronos
protocol; spreads in Table~\ref{tab:detection-full}); ``recon'' is the
native reconstruction residual (sd $0.066$, $0.142$, $0.123$). Scaling
the backbone $9\times$ leaves the embedding arm flat and drives the
reconstruction arm monotonically below chance, while per-window cost
grows $16\times$: on this decimated input, representation rather than scale is the bottleneck.}
\label{tab:moment-sweep}
\end{table}

\begin{table}[t]
\centering
\small
\begin{tabular}{@{}llc@{}}
\toprule
Model & status & AUROC \\
\midrule
Chronos-T5 (2024) & run (embed$+$kNN) & $0.940$ \\
TTM (2024--25) & run (both usages) & $0.55$ \\
MOMENT-1 (3 sizes) & run (sweep) & $0.72$ \\
TimeRadar (2026) & code only, no weights & --- \\
ChronosAD (2026) & emb.\ run; head needs labels & --- \\
UniFault (2025) & trained on PU/XJTU; labels & --- \\
\bottomrule
\end{tabular}
\caption{Foundation-model availability. ``Run'' models use the same
healthy-only LOO protocol and decimated-vibration input as Chronos; no
fault labels. MOMENT does not build on Python~3.13 (the removed
\texttt{pkgutil.ImpImporter}); we ran it at three sizes
(Table~\ref{tab:moment-sweep}) in a dedicated Python~3.10 environment.
The recent task-matched models are cited but are not same-budget
held-out baselines (checked 2026-06): TimeRadar releases no pretrained
weights (reproduction needs from-scratch pretraining); ChronosAD's head
consumes anomaly labels (its zero-shot-embedding part is the Chronos
row); UniFault is pretrained on Paderborn and XJTU-SY (in-distribution,
not held-out) and is few-shot with fault labels. None of the runnable
FMs approaches the closed-form chart ($0.969$ dynamics-only, $0.992$
augmented), which is also the cheapest to fit.}
\label{tab:fm-availability}
\end{table}

\section{Learned Condition-Invariance (Domain-Adversarial)}

Every learned baseline above is condition-agnostic in its
representation; the per-condition variants use the condition label only
to partition at scoring time. The direct learned counterpart to our
closed-form whitening is to \emph{learn} the invariance by
domain-adversarial training on the working condition, a
gradient-reversal autoencoder \citep{ganin2016domain} that confuses a
condition discriminator and detects by reconstruction error. We give it
the same label budget as our chart (condition labels, no fault labels),
the same 256-band log-spectrum input as the DeepOD suite, and the same
leave-one-healthy-unit-out protocol, and sweep the adversarial weight
$\lambda$ (Table~\ref{tab:dann-sweep}).

The device is inert. Detection peaks at $\lambda{=}0$, the plain
autoencoder ($0.964$); every adversarial setting matches or lowers it.
Across $\lambda$ up to ten times the reconstruction gradient a logistic
probe still recovers the working condition from the bottleneck with
accuracy at least $0.77$ (chance $0.25$) while reconstruction stays
intact, so the adversary cannot remove the condition no matter how hard
it is pushed, and forcing it does not help detection. On these spectra
condition and fault structure are not separable by a learned
quotient (the entanglement our diagnostics expose), whereas closed-form
whitening removes only the condition covariance direction analytically
and keeps the fault directions. The family's best setting, the plain
autoencoder at $0.964$, is a statistical tie with the dynamics-only
chart ($0.969$); none approaches the augmented chart ($0.992$), and
each trains for about $400\times$ the closed-form geometry fit (feature
extraction excluded on both sides; end to end the gap is about an order
of magnitude, as in the main text).

\begin{table}[t]
\centering
\small
\setlength{\tabcolsep}{5pt}
\begin{tabular}{@{}lccc@{}}
\toprule
$\lambda$ & AUROC & probe & s/fold \\
\midrule
$0$ (plain AE) & $0.964\pm0.034$ & $0.88$ & $4.0$ \\
$0.3$ & $0.936\pm0.043$ & $0.77$ & $4.1$ \\
$1$ & $0.962\pm0.032$ & $0.79$ & $4.7$ \\
$3$ & $0.946\pm0.045$ & $0.78$ & $4.9$ \\
$10$ & $0.956\pm0.045$ & $0.81$ & $4.8$ \\
\bottomrule
\end{tabular}
\caption{Domain-adversarial autoencoder on the working condition (same
input, protocol, and label budget as our chart). $\lambda$ is the
gradient-reversal weight; $\lambda{=}0$ is a plain autoencoder. AUROC is
reconstruction-error detection (mean $\pm$ sd over the six
leave-one-healthy-unit-out folds, the stronger of two scoring arms);
probe is a logistic classifier's accuracy at recovering the working
condition from the bottleneck (chance $0.25$); s/fold is training time.
Detection peaks without the adversary and the probe never falls below
$0.77$: the learned invariance device cannot separate condition from
fault; the best setting ties the dynamics-only chart ($0.964$ vs.\
$0.969$) and none approaches the augmented chart ($0.992$), with about
$400\times$ the geometry-fit time.}
\label{tab:dann-sweep}
\end{table}

\section{External System: Motor Detection Under Condition Shift}

The bearing benchmarks test the orbit quotient only indirectly:
Paderborn's leave-one-unit-out protocol keeps every operating condition
in training, and each XJTU unit runs at a single condition. To test the
quotient against a genuinely held-out condition, on a machine that is not
a bearing rig, we use a public three-phase induction-motor benchmark
\citep{chen2026motor}: three-axis vibration and three-phase stator
currents at $12.8$\,kHz for a healthy machine and induced electrical and
mechanical faults, across a filled $2\times3$ grid of load
($20,40$\,Nm) and speed ($1000,2000,3000$\,rpm). We take all six
torque-mode conditions and \emph{every} one of the $23$ fault classes the
benchmark records on this full grid (rotor, stator, bearing,
eccentricity, voltage, shaft-bend, and their pairwise compounds), so the
class set is fixed by the data, not selected by us; we window each
$90$\,s recording at $1$\,s and run leave-one-condition-out detection:
fit the standardizer,
condition whitener, and orbit quotient on healthy windows from five
conditions, then at the held-out condition score healthy versus each
fault by quotient residual. The chart is the per-channel ridge-AR map of
the main text, on the vibration channels (\texttt{ms\_vib}) or the
current channels (\texttt{ms\_curr}); the amplitude baseline is
per-channel quantiles (\texttt{amp\_vib}, \texttt{amp\_curr}).

The model-space vibration chart separates every one of the $23$ faults
from healthy at mean AUROC at least $0.996$ over the six held-out
conditions ($1.00$ on $22$ of $23$; the lowest single condition is
$0.977$, for ball (H)) (Table~\ref{tab:motor-loco}). Amplitude quantiles on
the same channels average $0.88$ but are fragile, collapsing to $0.51$ on
faults whose amplitude signature moves with the operating condition
(stator short $0.51$ and $0.56$, shaft bend $0.71$, bearing outer (L)
$0.73$); on the vibration channels the chart matches or exceeds amplitude
on every class. The gap is largest on the non-bearing distributed faults
(mean $+0.22$) and smaller on bearing faults (mean $+0.10$), where
amplitude already separates. On the current channels the comparison reverses (amplitude
generalizes better across the shift than AR), so the advantage is
specific to the vibration dynamics, not to any current-side signature.

\begin{table}[t]
\centering
\footnotesize
\setlength{\tabcolsep}{3pt}
\begin{tabular}{@{}lcccc@{}}
\toprule
fault & \texttt{ms\_vib} & \texttt{amp\_vib} & \texttt{ms\_curr} & \texttt{amp\_curr} \\
\midrule
\multicolumn{5}{@{}l}{\emph{bearing}}\\
ball (H)  & $0.996$ & $0.73$ & $0.62$ & $0.87$ \\
ball (L)  & $1.000$ & $0.94$ & $0.67$ & $0.89$ \\
inner (H) & $1.000$ & $1.00$ & $0.65$ & $0.83$ \\
inner (L) & $1.000$ & $1.00$ & $0.72$ & $0.85$ \\
outer (H) & $1.000$ & $1.00$ & $0.70$ & $0.88$ \\
outer (L) & $1.000$ & $0.73$ & $0.74$ & $0.91$ \\
\midrule
\multicolumn{5}{@{}l}{\emph{non-bearing (rotor / stator)}}\\
shaft bend       & $1.000$ & $0.71$ & $0.80$ & $0.85$ \\
broken bar       & $1.000$ & $0.81$ & $0.72$ & $0.84$ \\
dyn.\ ecc.\      & $1.000$ & $0.89$ & $0.70$ & $0.72$ \\
stat.\ ecc.\ (H) & $1.000$ & $0.83$ & $0.87$ & $1.00$ \\
stat.\ ecc.\ (L) & $1.000$ & $0.95$ & $0.84$ & $0.99$ \\
voltage unbal.\  & $1.000$ & $0.97$ & $1.00$ & $1.00$ \\
stator short (H) & $1.000$ & $0.51$ & $0.71$ & $0.90$ \\
stator short (L) & $1.000$ & $0.56$ & $0.71$ & $0.92$ \\
\midrule
\multicolumn{5}{@{}l}{\emph{compound (two faults)}}\\
outer$+$inner      & $1.000$ & $1.00$ & $0.71$ & $0.86$ \\
broken bar$+$inner & $1.000$ & $1.00$ & $0.77$ & $0.97$ \\
broken bar$+$outer & $1.000$ & $1.00$ & $0.70$ & $0.84$ \\
dyn.\ ecc.$+$inner & $1.000$ & $1.00$ & $0.81$ & $0.94$ \\
dyn.\ ecc.$+$outer & $1.000$ & $1.00$ & $0.74$ & $0.95$ \\
stat.\ ecc.$+$inner & $1.000$ & $1.00$ & $0.81$ & $1.00$ \\
stat.\ ecc.$+$outer & $1.000$ & $1.00$ & $0.80$ & $1.00$ \\
stator (H)$+$inner & $1.000$ & $0.88$ & $0.76$ & $0.89$ \\
stator (H)$+$outer & $1.000$ & $0.81$ & $0.87$ & $0.93$ \\
\midrule
mean ($23$ classes) & $\mathbf{1.00}$ & $0.88$ & $0.76$ & $0.91$ \\
\bottomrule
\end{tabular}
\caption{Leave-one-condition-out detection on the three-phase motor across
\emph{all} $23$ fault classes the benchmark records on the full
$2\times3$ condition grid (mean AUROC over six held-out conditions); the
benchmark itself fixes the class set. The model-space vibration
chart (\texttt{ms\_vib}) detects every class at AUROC $\ge 0.996$ under
condition shift, while amplitude on the same channels (\texttt{amp\_vib})
averages $0.88$ and collapses on faults whose amplitude moves with
condition. On the current channels the ranking reverses; the
advantage is specific to the vibration dynamics. Healthy-only; one
specimen per fault.}
\label{tab:motor-loco}
\end{table}

\paragraph{Strong baselines.} Amplitude is the
same-pipeline ablation, not a strong method. The category a held-out
condition really tests is condition-invariance, so we add the strongest
learned baselines on the identical leave-one-condition-out protocol and the
same condition-only label budget (Table~\ref{tab:motor-baselines}): a plain
deep autoencoder on $256$-band log spectra (the deep-reconstruction
family), a domain-adversarial autoencoder confusing the five seen
conditions through a gradient-reversal layer \citep{ganin2016domain} (the
learned-invariance family, the device of our bearing experiment), and a
Chronos-T5 zero-shot embedding with $k$-NN novelty (the foundation-model
family). The split is clean: methods with no invariance mechanism are
fragile under the shift (amplitude $0.88$, the foundation-model embedding
$0.75$), while methods that remove the condition match the chart, the deep
autoencoder at $0.995$ and the domain-adversarial net at $0.999$ against
the chart's $1.000$. The model-space chart is therefore \emph{not} uniquely
accurate on this benchmark; its advantage is cost and simplicity (a
$0.010$\,s closed-form geometry fit per fold with no gradient training,
against several seconds of training per fold for the learned baselines,
feature extraction not counted on either side, and a minute-scale
embedding pass for the foundation model) at matched accuracy.
Condition-invariant detection of these induced faults is feasible for any
representation that encodes the invariance; the contribution is that the
closed-form dynamics chart is one such representation, on an external
system, where the fault's transverse noncentrality (Prop.~A.2) exceeds the
held-out healthy elevation and the orbit-membership boundary (Prop.~A.4)
marks the impossibility endpoint.

\begin{table}[t]
\centering
\small
\begin{tabular}{@{}lcc@{}}
\toprule
method (motor LOCO) & mean AUROC & fit cost/fold \\
\midrule
model-space chart (ours) & $1.000$ & $\mathbf{0.010}$\,s \\
domain-adversarial AE & $0.999$ & $\sim 4$\,s \\
plain deep autoencoder & $0.995$ & $\sim 4$\,s \\
amplitude quantiles & $0.88$ & --- \\
Chronos-T5 embed $+$ kNN & $0.75$ & minutes \\
\bottomrule
\end{tabular}
\caption{Strong baselines on the motor leave-one-condition-out protocol
(mean AUROC over the $23$ fault classes and six held-out conditions), same
condition-only label budget. Methods that remove the operating
condition (the model-space quotient, the adversarial autoencoder, and
implicitly, through reconstruction, the deep autoencoder) all reach
$\ge 0.995$; methods without an invariance mechanism (amplitude, a
foundation-model embedding) are fragile. The closed-form chart matches the
learned methods with a fraction of their fitting time.}
\label{tab:motor-baselines}
\end{table}

\paragraph{The chart's separation is carried by dynamics, not energy.} The chart per channel is
$[\,\text{AR}(24)\text{ coefficients},\ \log\text{ residual scale},\
\log\text{ signal scale}\,]$; the last is amplitude. Dropping both scale
coordinates leaves the AR coefficients alone, which still score at least
$0.995$ on every class ($1.00$ on $22$ of $23$, means over held-out
conditions; the overall mean equals the full chart's to three decimals),
while the six energy coordinates alone average $0.78$ and collapse
to $0.42$ on the winding-plus-bearing compounds. Across every class the
AR coefficients alone carry the separation.

\paragraph{The advantage over amplitude is intrinsic to the representation.} With no
condition model at all (standardize on the five training conditions,
score Euclidean distance from the healthy mean), the AR chart on the
broken-bar fault already averages $0.96$ under the shift, whereas raw
amplitude drops to $0.36$ (below chance: the held-out condition's
amplitude offset swamps the fault). The orbit quotient lifts that chart
to $1.00$ and amplitude to $0.81$; it helps amplitude more but cannot
rescue it. Relative to amplitude features, the model-space coordinates are
intrinsically robust to the
operating condition while staying fault-sensitive. The main-text $+0.070$
same-geometry comparison isolates this property; the held-out condition
amplifies it.

\paragraph{Why it succeeds here and fails under extrapolation.} The
quotient does not erase the held-out condition: it removes the condition
\emph{mean} but not all of its within-condition scatter. A held-out
healthy recording is itself elevated, with a median quotient residual of
$26$ against $5$ for training healthy (pooled over the six folds), enough
to separate the two at AUROC $0.99$. Detection survives because the
fault departs much further still, reaching a median residual of $116$,
about $4.5\times$ the held-out healthy level, so within the held-out
condition faults separate from healthy at AUROC $1.00$. This margin is the feasible
side of the orbit boundary: the six conditions form a filled grid, so every
held-out (load, speed) lies in the span of the seen grid, but the quotient removes
only the in-span component of its centroid; the transverse remainder
elevates held-out healthy, and it stays below the fault departure
(detection survives by this margin, Prop.~A.2, not by clean removal of the
condition). Grouping the six held-out conditions by convex-hull position
in the load--speed rectangle shows no organizing effect: the four corner
cells (hull-exterior when held out) sit at median held-out healthy
residuals of $9.5$--$57.2$ and the two interior mid-speed cells at $17.7$
and $33.8$, and the fault median exceeds the held-out healthy median in
every fold (ratio at least $3.0$). The elevation tracks the transverse
remainder rather than hull position, consistent with the span reading
above. When a held-out condition \emph{extrapolates} beyond the seen
span, that elevation rises into the fault range and healthy windows read
as anomalous. On Paderborn, holding out the single 900\,rpm condition
while training on the three 1500\,rpm conditions drops the chart to
$0.73$--$0.75$ against $0.84$--$0.86$ for amplitude statistics, while the
three 1500\,rpm hold-outs stay at $0.98$ or above for both (Joint
Unit-by-Condition Hold-Out section). Because the held-out healthy elevation is real, a
deployable threshold needs per-condition or per-unit calibration, not a
global cutoff; the AUROC above is a within-condition ranking, which the
elevation leaves intact.

\paragraph{Caveat.} The benchmark provides one physical specimen per
fault, so this measures condition-invariant detection of induced faults,
not generalization to unseen fault specimens. The recording-identity
confound is bounded on two sides: held-out \emph{healthy} recordings at unseen
conditions are elevated yet stay far below the fault range (recording
novelty alone does not mimic a fault), and $23$
independent fault classes all depart by the same large margin. The
absolute scores are high because the induced faults are pronounced; the
reported finding is the model-space-versus-amplitude asymmetry under
condition shift, not the absolute value.

\end{document}